\pdfoutput=1
\documentclass[11pt,a4paper]{article}

\usepackage[utf8]{inputenc}
\usepackage[T1]{fontenc}
\usepackage[english]{babel}
\usepackage{lmodern}
\usepackage{microtype}

\usepackage[a4paper,top=2.3cm,bottom=2.3cm,left=2.4cm,right=2.4cm]{geometry}

\usepackage[numbers,sort&compress]{natbib}

\usepackage{amsmath}
\usepackage{amssymb}
\usepackage{amsfonts}
\usepackage{amsthm}
\usepackage{mathrsfs}
\usepackage{graphicx}
\usepackage{xcolor}
\usepackage{booktabs}
\usepackage{array}
\usepackage{threeparttable}
\usepackage{float}
\usepackage{algorithm}
\usepackage{algorithmicx}
\usepackage{algpseudocode}
\usepackage{enumitem}
\usepackage{caption}
\usepackage{subcaption}
\usepackage{titlesec}
\usepackage{xurl}
\usepackage{hyperref}

\hypersetup{
  colorlinks=true,
  linkcolor=blue!60!black,
  citecolor=blue!60!black,
  urlcolor=blue!60!black,
  pdftitle={Topological Root Isolation on Spherical Polygons for Exact Circular, Elliptical, and Oblique Cylinder Reconstruction},
  pdfauthor={Tolga Ozaslan},
  pdfsubject={},
  pdfkeywords={Cylinder reconstruction, minimal problems, computational geometry, spherical convex polygons, topological root isolation, elliptical and oblique cylinders, coordinate metrology},
  pdfcreator={LaTeX with hyperref}
}

\titleformat{\section}{\normalfont\large\bfseries}{\thesection.}{0.8em}{}
\titleformat{\subsection}{\normalfont\normalsize\bfseries}{\thesubsection}{0.8em}{}

\allowdisplaybreaks[2]
\renewenvironment{table*}[1][!htb]{\begin{table}[#1]}{\end{table}}
\renewenvironment{figure*}[1][!htb]{\begin{figure}[#1]}{\end{figure}}

\graphicspath{{figures/}}

\usepackage{tikz}
\usetikzlibrary{arrows.meta,calc,positioning,decorations.markings,angles,quotes}
\usepackage{cancel}

\DeclareMathAlphabet{\mathcal}{OMS}{cmsy}{m}{n}

\newcommand{\Point}[1]{\mathbf{#1}}
\newcommand{\Vector}[1]{\mathbf{#1}}

\newcommand{\etal}{\textit{et al.\;}}
\newcommand{\ie}{\textit{i.e.,\;}}
\newcommand{\Equation}{Eq.\;}
\newcommand{\Figure}{Fig.\;}
\newcommand{\Table}{Table\;}

\newcommand{\Definition}{Def.\;}
\newcommand{\Algorithm}{\textit{Algorithm\;}}
\newcommand{\Lemma}{\textit{Lemma\;}}
\newcommand{\Theorem}{\textit{Theorem\;}}

\newcommand{\Comb}[2]{\mathrm{C}(#1,#2)}

\newcommand{\Cylinder}{\mathcal{C}}
\newcommand{\Axis}{\hat{\alpha}}
\newcommand{\Radius}{\rho}
\newcommand{\Intercept}{\mathbf{p}}
\newcommand{\CylinderFullDefinition}{\mathcal{C} := \left\{\Axis, \Intercept, \Radius\right\}}

\newcommand{\Projective}[1]{\mathbb{P}^{#1}}
\newcommand{\Real}[1]{\mathbb{R}^{#1}}
\newcommand{\Sphere}{\mathbb{S}^2}
\newcommand{\Integers}{\mathbb{Z}}

\newcommand{\PointSet}{\mathcal{P}}
\newcommand{\VertexSet}{\mathcal{V}}
\newcommand{\EdgeSet}{\mathcal{E}}
\newcommand{\FaceSet}{\mathcal{F}}
\newcommand{\TripletSet}{\mathcal{T}}
\newcommand{\Hemisphere}{\mathcal{H}}
\newcommand{\SphPoly}{\mathcal{R}}
\newcommand{\AdmissibleUnion}{\mathcal{U}}
\newcommand{\AdmissibleInter}{\mathcal{I}}
\newcommand{\SubRegion}{\mathcal{K}}
\newcommand{\SubQueue}{\mathcal{Q}}
\newcommand{\RootSet}{\mathcal{S}}
\newcommand{\ZeroCurve}{\mathcal{Z}}
\newcommand{\OctEnvelope}{\mathcal{O}}

\newcommand{\ConvHull}[1]{\mathcal{CH}\left( #1 \right)}
\newcommand{\ConvHullInt}[1]{\mathcal{CH}^\circ\left( #1 \right)}
\newcommand{\ConvHullVerts}[1]{\mathcal{CH}_{\VertexSet}\left( #1 \right)}
\newcommand{\ConvHullEdges}[1]{\mathcal{CH}_{\EdgeSet}\left( #1 \right)}
\newcommand{\ConvHullFaces}[1]{\mathcal{CH}_{\FaceSet}\left( #1 \right)}

\newcommand{\UnitVec}[1]{\hat{\mathbf{#1}}}
\newcommand{\Plane}[1]{\pi_{\UnitVec{#1}}}
\newcommand{\Projection}[2]{\Plane{#1}\left( #2 \right)}
\newcommand{\Visible}[2]{\mathcal{V}_{\UnitVec{#1}}\left(#2\right)}

\graphicspath{{figures/}}

\newtheorem{theorem}{Theorem}[section]
\newtheorem{lemma}[theorem]{Lemma}

\newtheorem{corollary}[theorem]{Corollary}

\theoremstyle{definition}
\newtheorem{definition}{Definition}[section]

\begin{document}

\begin{center}
  {\LARGE\bfseries Topological Root Isolation on Spherical Polygons for Exact Circular, Elliptical, and Oblique Cylinder Reconstruction\par}
  \vspace{1.6ex}
  {\large Tolga \"Ozaslan\textsuperscript{1,*}\par}
  \vspace{0.8ex}
  {\small
    \textsuperscript{1}Department of Mechanical Engineering, Ankara Y{\i}ld{\i}r{\i}m Beyaz{\i}t University, Ankara, T\"urkiye\\
    \textsuperscript{*}Corresponding author. E-mail: \href{mailto:tozaslan@aybu.edu.tr}{tozaslan@aybu.edu.tr}\par
  }
\end{center}

\vspace{1.5ex}

\begin{abstract}
  Fitting cylindrical surfaces to three-dimensional point sets is a fundamental problem in computational geometry, computer-aided reverse engineering, and solid modeling.
Because the unknown axis orientation introduces non-linearity into the surface constraints, existing approaches rely on iterative nonlinear optimization, high-degree polynomial solvers that obscure the underlying geometric structure and incur high computational cost, or geometric heuristics that are valid only in restricted special cases.
In this study, we formulate a unified, solely geometric and topological framework for exact minimal and multi-point reconstruction of circular, elliptical, and oblique cylinders.
For a minimal five-point set, we first establish a necessary and sufficient convex hull test for silhouette admissibility, which confines all candidate cylinder axes to six interior-disjoint antipodal pairs of convex spherical polygons covering only a portion of the unit sphere.
For right circular cylinders, we further show that each feasible spherical region may contain zero, one, or multiple real cylinder solutions, which are detected and isolated through boundary contour integration (Brouwer degree) coupled with adaptive spatial partitioning where necessary.
Incorporating additional points beyond the minimal point set via spherical polygon intersection prunes spurious branches and monotonically contracts the feasible axis search space while always retaining the true axis.
Furthermore, because silhouette convexity is invariant under invertible planar affine transformations, the convex hull admissibility criterion and multi-point spherical polygon intersection extend directly to right elliptical cylinders and, by cross-sectional geometric duality, to oblique circular and elliptical cylinders.
Finally, we analyze the geometric conditioning and perturbation sensitivity of sampled point sets under slight coordinate noise.

\end{abstract}

\vspace{0.8ex}
\noindent\textbf{Keywords:} Cylinder reconstruction, minimal problems, computational geometry, spherical convex polygons, topological root isolation, elliptical and oblique cylinders, coordinate metrology.

\vspace{2ex}

\section{Introduction}

With the advances in range sensor technologies, capturing dense, accurate and precise 3D data at moderate costs became prevalent in metrology.
The application domain of this technology is vast, including as-built verification of industrial sites such as oil production and piping plants \citep{Maalek2019a, Kawashima2014jcde, Lee2021jcde, Chida2016jcde}, forest inventory and analysis \citep{Vosselman2004}, and reverse engineering to build CAD models of machine parts \citep{Marshall2001}, just to name a few.
Also 3D lidars are extensively used in mobile robot state estimation, mapping and navigation \citep{Ozaslan2018a, Zhang2014b}.
Low-level processing of point cloud data is often sufficient for tasks such as mapping, state-estimation, path planning and clustering fundamental to mobile robotics and object manipulation.
However, for higher-level tasks such as scene understanding, point cloud compression, and obstacle avoidance, extracting semantic information from raw data is essential.

Most man-made structures and objects, such as buildings, tools, and machine parts, are built based on CAD models.
Basic operations in CAD modeling such as extrusion, sweeping, and revolving naturally result in these objects being meaningful combinations of primitive shapes such as planes, spheres, cylinders, cones, etc.
Thus, such primitives can very well be fit to the raw point cloud data captured from these objects \citep{Ahmed2014c, Rabbani2005, Chaperon2001, Maalek2019a, Drost2015c, Qiu2014c}.
Though not as accurately compared to the man-made structures, tree stems and branches can be modeled with one or more of these primitives too \citep{liang.holopainen_itgrs12, Vosselman2004}.
Hence, application areas of fitting primitives to point cloud data include natural settings as well.

Fitting primitive shapes, cylinders in particular, to range data enjoys a rich history in the mathematics, robotics and computer vision literature.
Mathematics community contributed to the solution of the cylinder fitting problem with algebraic \citep{Lichtblau2007, Lichtblau2012, Beder2006, Al-Subaihi2017c} and geometric \citep{Devillers2003} approaches.
These studies isolate the problem from possible application domains and solely focus on the mathematical nuances which makes these solutions generic and invaluable.
Nevertheless, these approaches rely on iterative nonlinear optimization or high-degree polynomial solvers that obscure the underlying geometric structure and incur high computational cost.

The strategies pursued by the robotics and computer vision communities can roughly be grouped into three categories: voting \citep{Rabbani2005}, region growing \citep{Marshall2001, Kawashima2014jcde} and sample consensus based \citep{Chaperon2001, Beder2006}.
Most studies in this group usually focus on designing a processing pipeline to extract primitive shapes from a dataset collected at a particular setting or application such as an industrial site or for reverse engineering of machine parts.
These often make strong assumptions about the radii and orientation of the cylinders such as their axes being aligned with the reference frame axes \citep{Ahmed2014c} restricting their applicability to other scenarios.
The requirement of tuning several parameters which depend on the level of sensor noise is also another factor hindering their applicability to different data.

The proposed method lies somewhere between these two broad groups of studies.
We propose a novel method for constraining axis directions of cylinders fitted to minimal point sets at general positions.
Due to the non-linearity induced by the unknown cylinder axis, determining whether a minimal point configuration admits a valid cylinder, finding the number of possible solutions, and characterizing the submanifolds within which these solutions lie are challenging problems.
Through \textit{solely geometric and topological reasoning}, we first verify point set silhouette admissibility via three-dimensional convex hull analysis and show that admissible unit axis directions lie within six interior-disjoint antipodal pairs of closed convex spherical polygons on a unit sphere.
Within each feasible spherical region, zero, one, or multiple real circular cylinder solutions are detected and isolated via sparse boundary winding evaluation (Brouwer degree contour integration) coupled with adaptive spatial partitioning.
By adding more points to the minimal set and applying the same geometric reasoning via spherical polygon intersection, these regions can further be narrowed to pin down the solutions in the limit.
Furthermore, because silhouette convexity is invariant under invertible planar affine transformations, our spherical polygon admissibility and multi-point intersection framework applies directly to right elliptical cylinders and, by cross-sectional geometric duality, to oblique circular and elliptical cylinders.
Our method does not require an initial guess for the cylinder axis, making it suitable for automated point cloud segmentation and reverse engineering tools.
This also means that its performance does not degrade due to lack of good initial values.
Lastly, our method naturally works well with sparse data and distant data points are preferable over packed point sets.
We formalize this observation by analyzing the geometry of any sampled point set to assess whether it is \textit{ill-posed} (degenerate) or \textit{perturbation-sensitive}, where small perturbations cause the true solution to be missed.

The contributions of this work are given below:
\textit{(i)} We introduce a transformation for verifying point-set admissibility and reducing the search space of axis directions in the cylinder fitting problem for minimal point sets to six interior-disjoint antipodal pairs of convex spherical polygons.
The proposed method is deterministic and based solely on geometric operations that do not require abundant compute budget.
\textit{(ii)} We formulate a topological root-isolation method that detects and isolates zero, one, or multiple real cylinder solutions within each feasible spherical polygon through sparse boundary winding evaluation (contour integration) and adaptive spatial partitioning.
\textit{(iii)} We extend this method to non-minimal point sets, where results of multiple minimal set analyses are combined via spherical polygon intersection using solely geometric and efficient operations to contract the search space monotonically while retaining the ground-truth cylinder axis, with an explicit geodesic error bound given by the diameter of the intersected spherical polygon.
\textit{(iv)} We show via planar affine invariance and cross-sectional geometric duality that the proposed framework applies directly to right elliptical cylinders as well as oblique circular and elliptical cylinders.
\textit{(v)} We establish a geometric conditioning and perturbation sensitivity analysis to identify ill-posed and perturbation-sensitive point sets under slight coordinate noise.

\section{Related Literature}

The problem of fitting cylinders to minimal sets of points and efficient cylinder detection in raw point cloud data have attracted the attention of many researchers from different communities.
In this section we will go through a few of the many notable studies concerned about fitting primitive shapes, and cylinders in particular.
The first group of studies considered in this section proposed novel solutions to the fitting problem while the latter group combines existing methods to come up with a working pipeline usually aiming to perform shape fitting for a specific setting and dataset.

Devillers \etal~\citep{Devillers2003} proposed one of the closest approaches to ours.
Their work analyzes the cylinder fitting problem for four points, using a regular tetrahedron and its projections as seen by an observer at infinity.
The topology of the Delaunay triangulation of the tetrahedron’s vertices changes at specific viewing orientations, which are precisely defined by geometric relations.
The case of cylinders passing through five points is examined by considering two tetrahedra sharing a common face.
The existence and number of solutions are determined through topological analysis, and a closed-form solution is provided for the regular tetrahedron case.
However, this method does not generalize to arbitrary five-point configurations nor tolerate coordinate noise; by contrast, our approach associates the visibility constraints directly with the unit sphere to provide a geometrically more intuitive characterization of the admissible axis regions that also remains applicable in the presence of slight noise.
Bus\'e \etal~\citep{Buse2016} refine the approach by eliminating certain spurious solutions from~\citep{Devillers2003} through additional algebraic manipulations.

Beder \etal~\citep{Beder2006} present direct solutions for determination of cylinders for 9, 8, 7 and 6 points.
The solutions are formulated as sets of polynomial equations.
However, the same strategy did not work for the 5 point case and they split the problem into two stages: first determination of the axis and then cylinder position and its radius.
The common root of a set of $6^{th}$ order polynomials gives the fit which is cumbersome to compute.

In his two papers Lichtblau \citep{Lichtblau2007, Lichtblau2012} dives into a thorough algebraic analysis of circular right cylinder fitting to 5 points at general positions.
He could confirm that the maximum number of solutions is 6, and only an even number of these can be real-valued.
He also analyzes the point configurations that yield 6 real solutions, and the possible solutions when 4 points are coplanar.
However, solving the complex, multi-variate polynomials is highly compute demanding rendering it inappropriate for interactive and real-time applications.

Al-Subaihi~\citep{Al-Subaihi2017c} proposes a cylinder fitting method based on the minimization of the sum of squared orthogonal distances.
The solution is obtained through a gradient descent approach with its initial state obtained using an approximate algebraic fit.
The author tests this method only with points uniformly sampled around the cylinder axis casting doubts on its performance for partially viewed cylindrical objects.
Our proposed method is minimally affected by partial visibility of cylinder parts.
Lastly, Birdal \etal \citep{Birdal2020} presents a linear formulation on fitting quadrics to 4 oriented points.
The solution can be constrained to detect only a specific type of quadric including a circular right cylinder.
The authors also propose a voting scheme alternative to the vanilla Hough transform claimed to be faster than many similar works.

From a classical projective geometry standpoint, the problem of determining a cylinder of revolution through five points traces back to Laguerre~\citep{Laguerre1879} and companion bounds on cylindrical shells by Devillers~\citep{Devillers2003b}.
Subsequent projective and kinematic formulations by Zsombor-Murray and El~Fashny~\citep{ZsomborMurray2006}, Gfrerrer and Zsombor-Murray~\citep{Gfrerrer2009}, and Gallet \etal~\citep{Gallet2015} modeled quadrics of revolution through five points via cubic line complexes and rational surface projections, again reducing axis determination to the roots of a sixth-degree univariate polynomial.
Furthermore, the classical geometric theorems of Dandelin~\citep{Dandelin1822} and Chasles~\citep{Chasles1837} establish the cross-sectional duality between planar conic sections and cyclic sections of quadric cylinders, thereby relating oblique circular cylinders, right elliptical cylinders, and general oblique elliptical cylinders.
Nevertheless, existing minimal-point solvers remain restricted to right circular cylinders and do not characterize how coordinate perturbations affect the admissibility of candidate axis regions on the unit sphere.

In one of the earlier studies the authors of \citep{Marshall2001} describe a method for least-squares fitting of spheres, cylinders, cones and tori.
This work introduces a new distance faithful to the Euclidean distance which is then used to solve second order algebraic surface equations.
Particular to right cylinders, this work presents a separable non-linear least squares formulation reducing the complexity of the problem.
The main motivation is the reverse engineering of solid models and the authors assume dense depth images of the parts are available which restricts its applicability to sparse data.

In another early study Chaperon \etal \citep{Chaperon2001} splits the cylinder fitting problem into axis and radius/position estimation.
From the surface normals a Gaussian image is constructed which is then used to estimate a cylinder axis.
Points are projected onto the plane defined by the axis to estimate cylinder center and radius.
In their later work \citep{Chaperon2003} the authors construct a right circular cylinder from five points by simplifying the initial non-linear equations into multiple lesser degree polynomials.

The idea of separating axis estimation from position and radius estimation has been applied in various scenarios with minor modifications by several studies.
Vosselman~\citep{Vosselman2004} adopts this approach for cylinder fitting alongside other primitive shapes.
This method is further validated on an industrial site dataset by Rabbani~\citep{Rabbani2005} and Qiu~\citep{Qiu2014c}.

Ahmed \etal~\citep{Ahmed2014c} extend this approach by partitioning the 3D space into slices, fitting short cylinders, and subsequently merging them based on a distance metric to reconstruct pipes.
Rather than relying on axis estimates derived from surface normals, Ara\'ujo~\citep{Araujo2020} employs a sampling-based strategy, where directions are selected on a Gaussian sphere.
Each axis hypothesis is then tested by fitting a circle to the set of neighboring points projected along the tested axis.

A coarse-to-fine direction sampling approach is introduced by Su~\citep{Su2010}.
Initially, directions are sampled sparsely across the entire sphere.
After obtaining an initial axis estimate, new directions are sampled at a higher density around this estimate, and the process is recursively refined over multiple levels.
In the second stage of the proposed algorithm, the position and radius of the cylinders are estimated using the Hough transform.

A different two-stage approach for cylinder fitting is proposed by Nurunnabi \etal~\citep{Nurunnabi2017c}.
In this method, the cylinder axis is estimated using robust principal component analysis (PCA), while outlier effects are mitigated through the least trimmed squares method.
Nurunnabi \etal~\citep{Nurunnabi2019a} further improve this approach by introducing a more efficient and accurate outlier elimination strategy for both small and large point sets across varying radii and lengths.

Region-growing is another technique commonly used for estimating primitive shapes.
Tran \etal~\citep{Tran2015} estimate normal vectors and curvature at each point, clustering points with similar characteristics using a region-growing approach.
An accurate cylinder is then fitted to each cluster using mean-shift clustering.
Similarly, for as-built modeling of industrial piping systems from terrestrial laser-scanned point clouds, Kawashima \etal~\citep{Kawashima2014jcde} apply normal-based region growing followed by cylinder surface fitting and axis tracing, while Lee \etal~\citep{Lee2021jcde} refine connected pipeline axes using registered fitting port points.

In coordinate metrology, reference least-squares cylinder fitting standards established by Shakarji~\citep{Shakarji1998} and Shakarji and Srinivasan~\citep{Shakarji2018} formulate exact optimality conditions for orthogonal distance regression, but require accurate initial axis seeds to avoid local minima.
More recent studies and benchmarks have further advanced primitive, boundary, and multi-cylinder extraction in point clouds, including polygonal prism reconstruction in engineering facilities~\citep{Chida2016jcde}, feature curve extraction via developable strip intersection~\citep{Lee2016jcde}, surface boundary and edge reconstruction~\citep{Mineo2019jcde}, mechanical CAD primitive benchmarks~\citep{Li2019, Romanengo2022}, signed-distance-field geometric feature recognition~\citep{Hilbig2023jcde}, Gaussian-sphere region detection on organized depth maps~\citep{Moradi2021}, slicing-tracking-detection pipelines~\citep{Lu2022}, iterative pipeline segmentation~\citep{Cao2025}, fuzzy point cloud fitting via weighted PCA~\citep{Verhoeven2025}, and single-view edge--point cloud fusion~\citep{Zhang2026sensors}.
Notably, Zhang \etal~\citep{Zhang2025tim} recently introduced a minimal five-degree-of-freedom orthonormal representation that removes redundant parameter constraints during nonlinear least-squares cylinder fitting in noisy point clouds by coupling a coarse-to-fine axis search with Levenberg--Marquardt optimization on the rotation group.
While these methods improve downstream segmentation and local iterative refinement, they either rely on surface normal estimates and heuristic parameter tuning or require reliable initial axis hypotheses.
Moreover, they do not formulate an explicit axis search space, are not purely geometric, and do not generalize minimal-point axis admissibility to elliptical or oblique cylinders.
By contrast, the present work decomposes the unit sphere into admissible convex spherical polygons using solely geometric and topological operations, isolates all real minimal-set circular cylinder roots via boundary contour integration (Brouwer degree), and extends multi-point spherical polygon intersection directly to right elliptical and oblique cylinders.
Furthermore, our framework evaluates the geometric conditioning of sampled point configurations to identify ill-posed and perturbation-sensitive sets under slight coordinate noise.

\section{Preliminaries}

\subsection{Cylinder Parametrization and Antipodal Equivalence}
A right circular cylinder is uniquely defined by 5 parameters: 2 for the unit axis direction, $\Axis \in \Projective{2}$, 2 for the axis-plane intercept, $\Intercept \in \Plane{\alpha} \cong \Real{2}$ with $\Intercept^\top \Axis = 0$, and 1 for the radius, $\Radius \in \Real{}_+$.
For clarity of exposition, the mathematical symbols, geometric operators, and subscript/superscript conventions used throughout this paper are summarized in \Table \ref{tab:notation} and \Table \ref{tab:notation_cont}.

\begin{table*}[!htb]
	\centering
	\caption{Notation and geometric operators ordered by dependency (Part~I: cylinder parametrization, projection, and convex hull).}
	\label{tab:notation}
	\begingroup
	\footnotesize
	\linespread{0.95}\selectfont
	\renewcommand{\arraystretch}{1.05}
	\setlength{\aboverulesep}{1.5pt}
	\setlength{\belowrulesep}{2.0pt}
	\setlength{\tabcolsep}{0pt}
	\begin{tabular*}{\textwidth}{@{}p{0.27\textwidth}@{\extracolsep{\fill}}p{0.70\textwidth}@{}}
		\toprule
		\textbf{Symbol / Operator} & \textbf{Description} \\
		\midrule
		\multicolumn{2}{@{}l}{\emph{Point Sets, Cylinder Parametrization, and Orthographic Projection}} \\
		\cmidrule{1-2}
		$\Comb{n}{k}$ & Binomial coefficient $\frac{n!}{k!(n-k)!}$ \\
		$\PointSet = \{\Point{p}_1, \dots, \Point{p}_N\}$ & Input 3D point set of cardinality $N$ ($N = 5$ for a minimal set) \\
		$\Axis \in \Sphere$ & Unit cylinder axis direction (with antipodal equivalence $\pm\Axis$) \\
		$\Plane{n}$ & Plane through the origin orthogonal to unit vector $\UnitVec{n} \in \Sphere$ \\
		$\Projection{n}{\Point{q}}$ & Orthographic projection $(\mathbf{I}_3 - \UnitVec{n}\UnitVec{n}^\top)\Point{q}$ onto $\Plane{n}$ \\
		$\Projection{n}{\PointSet}$ & Projected point set $\{\Projection{n}{\Point{p}_i} \mid \Point{p}_i \in \PointSet\} \subset \Plane{n}$ \\
		$\Intercept \in \Plane{\alpha}$ & Cylinder axis intercept point on $\Plane{\alpha}$ ($\Intercept^\top \Axis = 0$) \\
		$\Radius \in \Real{}_+$ & Radius of a right circular cylinder \\
		$\Cylinder := \{\Axis, \Intercept, \Radius\}$ & Right circular cylinder with lateral surface $\partial\Cylinder$ \\
		\addlinespace[2pt]
		\multicolumn{2}{@{}l}{\emph{Convex Hull and Projected Silhouette}} \\
		\cmidrule{1-2}
		$\ConvHull{\PointSet}$ & Convex hull of $\PointSet$ (in 3D for $\PointSet \subset \Real{3}$, or in 2D on $\Plane{n}$) \\
		$\ConvHullInt{\PointSet}$ & Strict interior of $\ConvHull{\PointSet}$ \\
		$\partial\ConvHull{\Projection{n}{\PointSet}}$ & Silhouette (2D convex hull boundary) of $\PointSet$ on $\Plane{n}$ \\
		$\ConvHullVerts{\PointSet}$ & Vertex set $\VertexSet$ of $\ConvHull{\PointSet}$ \\
		$\ConvHullEdges{\PointSet}$ & Edge set $\EdgeSet$ of $\ConvHull{\PointSet}$ \\
		$\ConvHullFaces{\PointSet}$ & Outwardly oriented triangular face set $\FaceSet$ of $\ConvHull{\PointSet}$ \\
		\bottomrule
	\end{tabular*}
	\endgroup
\end{table*}

\noindent A point $\Point{q} \in \Real{3}$ lies on the surface of the cylinder $\partial\Cylinder$ if and only if its orthogonal distance to the axis line equals $\Radius$, which is expressed as
\begin{align}
	\left\| \left( \mathbf{I}_3 - \Axis\Axis^\top \right) \left( \Point{q} - \Intercept \right) \right\|^2 = \Radius^2, \label{equ:cylinder_surface}
\end{align}
where $\Projection{\alpha}{\Point{q}} = \left( \mathbf{I}_3 - \Axis\Axis^\top \right) \Point{q}$ denotes the orthographic projection of $\Point{q}$ onto the plane $\Plane{\alpha}$ with unit normal $\Axis$.
Hence, a non-degenerate minimal set of 5 points suffices to fit a right circular cylinder.

\begin{table*}[!htb]
	\centering
	\caption{Notation and geometric operators ordered by dependency (Part~II: face visibility, spherical polygons, and root isolation).}
	\label{tab:notation_cont}
	\begingroup
	\footnotesize
	\linespread{0.95}\selectfont
	\renewcommand{\arraystretch}{1.05}
	\setlength{\aboverulesep}{1.5pt}
	\setlength{\belowrulesep}{2.0pt}
	\setlength{\tabcolsep}{0pt}
	\begin{tabular*}{\textwidth}{@{}p{0.27\textwidth}@{\extracolsep{\fill}}p{0.70\textwidth}@{}}
		\toprule
		\textbf{Symbol / Operator} & \textbf{Description} \\
		\midrule
		\multicolumn{2}{@{}l}{\emph{Face Visibility, Admissible Spherical Polygons, and Multi-Point Intersection}} \\
		\cmidrule{1-2}
		$f_j \in \FaceSet$ & $j$-th triangular face of $\ConvHull{\PointSet}$ ($j \in \{1, \dots, 6\}$ for $N = 5$) \\
		$\UnitVec{n}_j \in \Sphere$ & Outward unit normal vector of face $f_j$ \\
		$\Visible{n}{f_j}$ & Visibility predicate of face $f_j$ along $\UnitVec{n}$ ($\UnitVec{n} \cdot \UnitVec{n}_j < 0$) \\
		$\Hemisphere_j^- \subset \Sphere$ & Closed visible hemisphere $\{\UnitVec{\alpha} \in \Sphere \mid \UnitVec{\alpha} \cdot \UnitVec{n}_j \le 0\}$ of $f_j$ \\
		$\Hemisphere_j^+ \subset \Sphere$ & Closed invisible hemisphere $\{\UnitVec{\alpha} \in \Sphere \mid \UnitVec{\alpha} \cdot \UnitVec{n}_j \ge 0\}$ of $f_j$ \\
		$\TripletSet_k \subset \{1, \dots, 6\}$ & $k$-th connected, cycle-free visible face index triplet ($k \in \{1, \dots, 6\}$) \\
		$\tilde{\Vector{n}}_j \in \Sphere$ & Triplet-signed normal of $f_j$ ($-\UnitVec{n}_j$ if $j \in \TripletSet_k$, $+\UnitVec{n}_j$ if $j \notin \TripletSet_k$) \\
		$\SphPoly_k \subset \Sphere$ & $k$-th admissible spherical polygon defined by $\TripletSet_k$ (antipode $-\SphPoly_k$) \\
		$\VertexSet_k \subset \partial\SphPoly_k$ & Ordered vertex set of $\SphPoly_k$ \\
		$\AdmissibleUnion(\PointSet) \subset \Sphere$ & Union $\bigcup_{k=1}^6 (\SphPoly_k \cup -\SphPoly_k)$ of admissible polygons for $\PointSet$ \\
		$\AdmissibleInter_N, \AdmissibleInter_N^* \subset \Sphere$ & Multi-point spherical intersection (\Equation \ref{equ:multipoint_intersection}) and primary convex component (\Equation \ref{equ:multipoint_primary_component}) \\
		\addlinespace[2pt]
		\multicolumn{2}{@{}l}{\emph{Topological Root Isolation and Geometric Conditioning}} \\
		\cmidrule{1-2}
		$F(\UnitVec{u}) = \Bigl(f_1(\UnitVec{u}), f_2(\UnitVec{u})\Bigr)^\top$ & Algebraic concyclicity mapping $F : \Sphere \to \Real{2}$ \\
		$E(\UnitVec{u})$ & Scalar concyclicity cost $\frac{1}{2}\|F(\UnitVec{u})\|^2$ \\
		$\nabla_{\Sphere} f_i(\UnitVec{u})$ & Intrinsic spherical gradient of $f_i$ on the tangent plane $\Plane{u}$ \\
		$J_F(\UnitVec{u})$ & $2 \times 2$ intrinsic spherical Jacobian matrix of $F(\UnitVec{u})$ \\
		$D(\UnitVec{u})$ & Intrinsic Jacobian determinant $\det J_F(\UnitVec{u})$ \\
		$W(\SphPoly_k)$ & Boundary winding number (Brouwer degree $\deg(F, \SphPoly_k, \mathbf{0})$) on $\partial\SphPoly_k$ \\
		$\SubRegion \subset \SphPoly_k$ & Spherical sub-triangle generated during spatial partitioning of $\SphPoly_k$ \\
		$\SubQueue$ & Active BFS priority queue of sub-regions $\SubRegion$ \\
		$\RootSet, \RootSet_k$ & Set of isolated cylinder solutions overall and within polygon $\SphPoly_k$ \\
		$h_{\min}(f_j)$ & Minimum altitude of hull face $f_j$ \\
		$\mu(\PointSet, \Axis)$ & Spherical geodesic boundary margin of $\Axis \in \SphPoly_{k^*}$ \\
		\bottomrule
	\end{tabular*}
	\endgroup
\end{table*}

However, as will be shown, multiple cylinders can be fit to a given proper minimal point set.
Lastly, it should be highlighted that this work assumes that a cylinder extends indefinitely along its center line.
A direct geometric consequence of this infinite extent is the \emph{equivalence of antipodal axis directions}: for any unit vector $\Axis \in \Sphere$, its antipode $-\Axis$ defines the exact same line in $\Real{3}$, the same orthogonal projection operator $\mathbf{I}_3 - (-\Axis)(-\Axis)^\top = \mathbf{I}_3 - \Axis\Axis^\top$, and the same cylinder surface in \Equation \ref{equ:cylinder_surface}.
Therefore, antipodal points $\pm\Axis$ on the unit sphere $\Sphere$ are synonymous and represent a single undirected axis in the real projective plane $\Projective{2}$.
This antipodal equivalence halves the axis search space on $\Sphere$ and ensures that every admissible axis region and every solution on $\Sphere$ appears as a symmetric antipodal pair.

\subsection{Source of Non-linearity}
The main challenge in fitting a cylinder arises from the unknown axis, as determining it involves vector normalization, which introduces non-linear terms into the formulation~\citep{Lichtblau2012}.
Specifically, for an unnormalized direction vector $\Vector{v} \in \Real{3} \setminus \{\mathbf{0}\}$ with $\Axis = \Vector{v} / \|\Vector{v}\|$, expanding \Equation \ref{equ:cylinder_surface} for five points $\Point{p}_1, \dots, \Point{p}_5 \in \PointSet$ and eliminating the linear center and radius parameters yields coupled high-degree polynomial equations in the components of $\Vector{v}$~\citep{Beder2006, Lichtblau2012, Buse2016}.

Rather than solving these non-linear equations over the entire sphere, the solution space can be narrowed to a set of interior-disjoint spherical polygonal regions using solely \emph{geometric} constraints on $\Sphere$.
To achieve this, we construct the 3D convex hull of a proper minimal set of 5 points and analyze the orientations of its faces through face visibility constraints.
Combining these constraints via elementary linear vector operations (dot and cross products) defines the admissible axis regions as convex spherical polygons, eliminating the need for unconstrained global polynomial root finding over $\Sphere$.

\subsection{Coordinate Pre-Conditioning}
\label{sec:coordinate_preconditioning}

In practical applications, the spatial offset and physical scale of the input coordinates $\PointSet = \{\Point{p}_1, \dots, \Point{p}_N\} \subset \Real{3}$ are not known in advance.
Evaluating 3D convex hull volume predicates, cross-product face normals, and high-degree polynomial concyclicity determinants directly on raw coordinates that lie far from the origin ($\|\Point{p}_i\| \gg 1$) or span extreme orders of magnitude leads to floating-point exponent overflow/underflow and severe loss of mantissa significance (catastrophic cancellation).

To optimize floating-point precision prior to constructing $\ConvHull{\PointSet}$ and executing subsequent numerical routines, we apply a similarity pre-conditioning transformation that centers the point set at the origin $\mathbf{0} = (0, 0, 0)^\top$ and normalizes its spatial extent to the symmetric interval $[-1, +1]^3$ (rather than $[0, 1]^3$).
First, the geometric center (sample mean) of the point set,
\begin{align}
	\bar{\Point{p}} = \frac{1}{N} \sum_{i=1}^N \Point{p}_i, \label{equ:point_centroid}
\end{align}
is subtracted from each point so that the translated configuration is centered at $\mathbf{0} = (0, 0, 0)^\top$.
Second, let
\begin{align}
	s_{\mathrm{box}} = \max_{1 \le i \le N} \left\| \Point{p}_i - \bar{\Point{p}} \right\|_\infty = \max_{1 \le i \le N} \,\max_{d \in \{x, y, z\}} \left| \left( \Point{p}_i - \bar{\Point{p}} \right)_d \right| > 0 \label{equ:aabb_scale}
\end{align}
denote the maximum coordinate half-extent of the centered axis-aligned bounding box (AABB) around the origin.
Each input point $\Point{p}_i \in \PointSet$ is then mapped to its normalized counterpart
\begin{align}
	\hat{\Point{p}}_i = \frac{\Point{p}_i - \bar{\Point{p}}}{s_{\mathrm{box}}} \in [-1, +1]^3, \quad i \in \{1, \dots, N\}, \label{equ:aabb_normalization}
\end{align}
so that $\frac{1}{N}\sum_{i=1}^N \hat{\Point{p}}_i = \mathbf{0}$ and $\max_{i, d} |(\hat{\Point{p}}_i)_d| = 1$.
Because the mapping $\Point{p}_i \mapsto \hat{\Point{p}}_i$ in \Equation \ref{equ:aabb_normalization} is a similarity transformation with positive isotropic scale $s_{\mathrm{box}} > 0$, all relative edge vectors scale as $\hat{\Point{p}}_b - \hat{\Point{p}}_a = s_{\mathrm{box}}^{-1}(\Point{p}_b - \Point{p}_a)$.
Consequently, the combinatorial face structure of $\ConvHull{\PointSet}$, its outward unit face normals $\UnitVec{n}_j \in \Sphere$, the face visibility hemispheres $\Hemisphere_j^\mp$, the admissible spherical polygons $\SphPoly_k \subset \Sphere$, and the isolated unit cylinder axes $\Axis \in \RootSet \subset \Sphere$ are \emph{strictly invariant} under \Equation \ref{equ:aabb_normalization}.
Once a cylinder solution $\{\Axis, \hat{\Intercept}, \hat{\Radius}\}$ is obtained in the normalized coordinate system, the exact parameters in the original coordinate frame are recovered in closed form via
\begin{align}
	\Intercept = s_{\mathrm{box}}\,\hat{\Intercept} + \left( \mathbf{I}_3 - \Axis\Axis^\top \right) \bar{\Point{p}}, \qquad \Radius = s_{\mathrm{box}}\,\hat{\Radius}. \label{equ:denormalization}
\end{align}
Throughout the remainder of the paper, we assume without loss of generality that the input point set $\PointSet$ has been pre-conditioned into $[-1, +1]^3$ around $\mathbf{0}$ via \Equation \ref{equ:aabb_normalization}.

\subsection{Degenerate Point Sets}

The input points are assumed to be noise-free and in general positions, raising the question of whether every combination of minimal point sets can define a cylinder.
This question is addressed by analyzing the 3D convex hull of the point set and characterizing the geometric configurations under which the convex hull precludes any valid cylindrical surface.

\begin{definition}[Silhouette]
	\label{def:silhouette}
	Let $\PointSet \subset \Real{3}$ be a set of points, and let $\ConvHull{\PointSet}$ denote its 3D convex hull.
	Suppose $\Plane{n}$ is a plane with normal $\UnitVec{n}$, and let $\Projection{n}{\PointSet}$ be the orthographic projection of $\PointSet$ onto $\Plane{n}$.
	The boundary of the 2D convex hull of the projected points, $\partial\ConvHull{\Projection{n}{\PointSet}}$, is referred to as the \emph{silhouette} of $\ConvHull{\PointSet}$ under the orthographic projection $\Projection{n}{\bullet}$~\citep{Kettner1997, Biedl2011, glisse2003theoretical} (where $\ConvHull{\bullet}$ denotes a 2D convex hull when the input point set is coplanar, and a 3D convex hull otherwise).
\end{definition}

\begin{figure}[t]
	\centering
	\includegraphics[width=0.72\columnwidth]{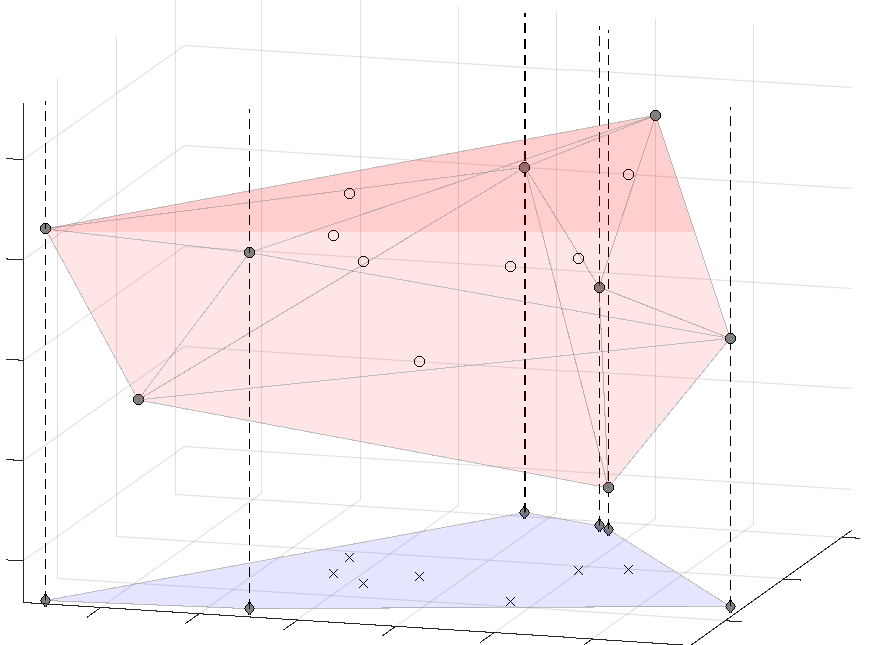}
	\caption{
		A generic point set, $\PointSet$, along with its 3D convex hull, $\ConvHull{\PointSet}$, and silhouettes for two distinct projection planes $\ConvHull{\Projection{n}{\PointSet}}$ and $\ConvHull{\Projection{m}{\PointSet}}$.
		This example demonstrates that a point, $\Point{q} \in \Real{3}$, inside the 3D convex hull projects to the interior of its silhouette irrespective of the projection plane, \ie $\forall \UnitVec{n}, \Point{q} \in \ConvHullInt{\PointSet} \Rightarrow \Projection{n}{\Point{q}} \in \ConvHullInt{\Projection{n}{\PointSet}}$.
	}
	\label{fig:silhouette}
\end{figure}
\begin{lemma}[Projected Point Inclusion]
	If there exists a point $\Point{q} \in \ConvHullInt{\PointSet}$, then $\Projection{n}{\Point{q}} \in \ConvHullInt{\Projection{n}{\PointSet}}$ for every projection direction $\UnitVec{n} \in \Sphere$.
	\label{lemma:proj_pt_incl}
\end{lemma}
\begin{proof}
	Since $\Point{q} \in \ConvHullInt{\PointSet}$ ($\ConvHullInt{\bullet}$ is the open interior of $\ConvHull{\bullet}$ in $\Real{3}$), there exists an open Euclidean ball $B_\varepsilon(\Point{q}) \subset \ConvHull{\PointSet}$, and every point in $\ConvHull{\PointSet}$ can be expressed as a convex combination of the points in $\PointSet$:
	\begin{align}
		\Point{q} = \sum_{i=1}^n \lambda_i \Point{p}_i, \quad \text{where } \lambda_i \geq 0 \text{ and } \sum_{i=1}^n \lambda_i = 1.
	\end{align}
	Because the orthographic projection operator $\Projection{n}{\bullet} : \Real{3} \to \Plane{n}$ is a surjective linear map, linearity yields
	\begin{align}
		\Projection{n}{\Point{q}}
		= \Projection{n}{\sum_{i=1}^n \lambda_i \Point{p}_i}
		= \sum_{i=1}^n \lambda_i \Projection{n}{\Point{p}_i} \in \ConvHull{\Projection{n}{\PointSet}},
	\end{align}
	and $\Projection{n}{\bullet}$ maps the 3D open ball $B_\varepsilon(\Point{q}) \subset \ConvHull{\PointSet}$ onto the 2D open disk $B_\varepsilon^{\Plane{n}}\bigl(\Projection{n}{\Point{q}}\bigr) = \Projection{n}{B_\varepsilon(\Point{q})} \subset \ConvHull{\Projection{n}{\PointSet}}$ in $\Plane{n}$.
	Therefore, $\Projection{n}{\Point{q}}$ lies strictly inside the 2D interior $\ConvHullInt{\Projection{n}{\PointSet}}$ for every $\UnitVec{n} \in \Sphere$.
\end{proof}

\begin{definition}[Degenerate Point Set]
	\label{def:degenerate_set}
	A finite point set $\PointSet \subset \Real{3}$ is said to be \emph{degenerate} (\emph{ill-posed}) with respect to right circular cylinder fitting if no right circular cylinder exists whose surface contains all points in $\PointSet$.
	Conversely, $\PointSet$ is \emph{non-degenerate} if at least one such cylinder exists.
\end{definition}

Determining whether an input point set $\PointSet$ is degenerate requires a low-complexity geometric test that depends solely on the coordinates of $\PointSet$ and is independent of the unknown cylinder axis and radius.
Such a necessary geometric criterion follows from the silhouette condition satisfied by any point set sampled from a cylindrical surface:
\begin{definition}[Admissible Configuration]
	A point set, $\PointSet$, and a projection vector, $\UnitVec{n}$, are said to form an \emph{admissible configuration} if, upon projection onto the plane $\Plane{n}$, all projected points lie on the resulting silhouette, that is
	$\forall \Point{q} \in \PointSet, \Projection{n}{\Point{q}} \in \partial\ConvHull{\Projection{n}{\PointSet}}$.
	Conversely, the configuration is said to be \emph{inadmissible} if there exists at least one point whose projection lies strictly in the interior of the silhouette, that is, $\exists \Point{q} \in \PointSet, \Projection{n}{\Point{q}} \in \ConvHullInt{\Projection{n}{\PointSet}}$.
	\label{def:admissible_conf}
\end{definition}

If a point set and direction vector pair $\{\PointSet, \UnitVec{n}\}$ constitutes an admissible configuration, it satisfies the necessary geometric condition for $\UnitVec{n}$ to serve as a candidate cylinder axis.
Conversely, if the configuration is inadmissible for every $\UnitVec{n} \in \Sphere$, no cylinder can pass through $\PointSet$.
For a minimal five-point set, this yields a necessary and sufficient convex hull test for the existence of admissible silhouette directions (and hence a fast sufficient criterion for cylinder degeneracy):
\begin{theorem}[Degenerate Minimal Set]
	A minimal set of 5 points $\PointSet \subset \Real{3}$ in general position admits a non-empty set of admissible silhouette directions on $\Sphere$ if and only if its 3D convex hull $\ConvHull{\PointSet}$ has 5 vertices and 6 triangular faces.
	Consequently, if $\ConvHull{\PointSet}$ has fewer than 5 vertices or, equivalently, fewer than 6 triangular faces, $\PointSet$ is \emph{degenerate} and no real right circular cylinder can be fit to $\PointSet$.
	\label{theorem:degenerate_minimal_set}
\end{theorem}
\begin{proof}
	Let $\CylinderFullDefinition$ denote a right circular cylinder.
	If the points $\PointSet$ lie on the surface $\partial \Cylinder$ and the projection direction $\UnitVec{n}$ aligns with the cylinder axis $\Axis$, the projections $\Projection{\alpha}{\PointSet}$ lie on a circle of radius $\Radius$ in $\Plane{\alpha}$.
	Because any finite set of distinct points on a circle is in strictly convex position, all five projected points lie on $\partial\ConvHull{\Projection{\alpha}{\PointSet}}$, forming an admissible configuration.
	Under general position (no four points of $\PointSet$ coplanar), $\ConvHull{\PointSet}$ is a 3D simplicial polytope with $F = 2V - 4$ triangular faces (by Euler's formula $V - E + F = 2$ and $3F = 2E$).
	If $V < 5$ (equivalently $F < 6$), then $V = 4$ and the fifth point of $\PointSet$ lies strictly in $\ConvHullInt{\PointSet}$; by \Lemma \ref{lemma:proj_pt_incl}, its projection onto \emph{any} plane $\Plane{n}$ lies strictly inside $\ConvHullInt{\Projection{n}{\PointSet}}$, yielding an inadmissible configuration for every $\UnitVec{n} \in \Sphere$.
	Conversely, when $V = 5$ and $F = 6$, $\ConvHull{\PointSet}$ is a triangular bipyramid with apices $\Point{a}, \Point{b}$ and equatorial vertices $\Point{c}, \Point{d}, \Point{e}$ (9 of the 10 vertex pairs are hull edges, the exception being $\Point{a}\Point{b}$).
	By Radon's theorem, $\PointSet$ splits into two parts with intersecting convex hulls; since no point lies inside the tetrahedron of the other four, this must be a segment piercing a triangle, and since every other segment is a hull edge, the segment $\Point{a}\Point{b}$ crosses the triangle $\Point{c}\Point{d}\Point{e}$ at an interior point $\Point{x} = \lambda_c\Point{c} + \lambda_d\Point{d} + \lambda_e\Point{e}$ ($\lambda_i > 0$).
	Projecting along the equatorial hull edge direction $\UnitVec{n} \parallel \Point{e} - \Point{d}$ merges $\Point{d}, \Point{e}$ into a single point $\bar{\Point{p}}$ and maps $\Point{x}$ to $\bar{\Point{x}} = \lambda_c\bar{\Point{c}} + (\lambda_d + \lambda_e)\bar{\Point{p}} \in \operatorname{int}(\bar{\Point{p}}\bar{\Point{c}}) \cap \operatorname{int}(\bar{\Point{a}}\bar{\Point{b}})$, so the diagonals $\bar{\Point{a}}\bar{\Point{b}}$ and $\bar{\Point{p}}\bar{\Point{c}}$ cross at $\bar{\Point{x}}$ and $\bar{\Point{a}}, \bar{\Point{p}}, \bar{\Point{b}}, \bar{\Point{c}}$ form a strictly convex quadrilateral (already placing all five projected points on $\partial\ConvHull{\Projection{n}{\PointSet}}$).
	Tilting $\UnitVec{n}$ slightly in the plane spanned by $\UnitVec{n}$ and $\bar{\Point{b}} - \bar{\Point{a}}$ separates $\bar{\Point{d}}$ and $\bar{\Point{e}}$ along the supporting direction $\bar{\Point{b}} - \bar{\Point{a}}$ at $\bar{\Point{p}}$, keeping all five vertices strictly extreme as a convex pentagon and yielding the non-empty admissible set characterized in \Theorem \ref{theorem:six_spherical_polygons}.
	\Algorithm \ref{alg:isDegenerate} summarizes this test.
\end{proof}

\section{The Minimal Fitting Problem}

\subsection{Face Visibility and Points on Silhouette}

Once a minimal point set $\PointSet$ is verified to be non-degenerate via \Theorem \ref{theorem:degenerate_minimal_set}, the next requirement is a low-complexity criterion to determine which axis directions $\UnitVec{\alpha} \in \Sphere$ form an admissible configuration with $\PointSet$.

\begin{algorithm}[t]
	\caption{Check if a 5-Point Set is Degenerate}
	\label{alg:isDegenerate}
	\begin{algorithmic}[1]
		\Require $\PointSet \subset \Real{3}$ \Comment{Input: 3D point set}
		\Ensure \textbf{True} if the point set is degenerate, \textbf{False} otherwise

		\If{$|\PointSet| \neq 5$}
		\State \Return \textbf{True}
		\EndIf

		\State $\hat{\PointSet} \gets \operatorname{PreCondition}(\PointSet)$ via \Equation \ref{equ:aabb_normalization} \Comment{Translate centroid to origin and scale AABB}
		\State $(V, F) \gets \operatorname{ConvHull}(\hat{\PointSet})$ \Comment{Compute 3D convex hull}
		\State $\text{num\_faces} \gets |F|$
		\State $\text{num\_vertices} \gets |V|$

		\If{$\text{num\_faces} \neq 6$ \textbf{or} $\text{num\_vertices} \neq 5$}
		\State \Return \textbf{True}
		\Else
		\State \Return \textbf{False}
		\EndIf
	\end{algorithmic}
\end{algorithm}

Projecting $\PointSet$ onto $\Plane{\alpha}$ for individual candidate axes and computing the 2D convex hull is computationally inefficient when characterizing a continuum of directions across $\Sphere$.
Instead, the silhouette admissibility condition can be expressed directly in terms of the outward normals of the 3D convex hull faces.

\subsubsection*{Geometric Criteria for Axis Admissibility}

Let $\PointSet$ denote a minimal set of points sampled from the surface of a right circular cylinder, $\partial \Cylinder$, with unknown parameters.
As established in the proof of \Theorem \ref{theorem:degenerate_minimal_set}, the following condition must hold for the true axis of the cylinder, denoted by $\Axis$:
\begin{align}
	\ConvHullVerts{\Projection{\alpha}{\PointSet}} = \Projection{\alpha}{\PointSet}, \label{equ:hull_vertices_equal_all_vertices}
\end{align}
which implies that all projected points lie on the silhouette of the convex hull when projected along the true axis.

Other than the true axis $\Axis$, there exist infinitely many direction vectors for which \Equation \ref{equ:hull_vertices_equal_all_vertices} holds, although for a generic admissible direction the projected points form a convex pentagon rather than a circle.
We refer to any direction vector $\UnitVec{\alpha} \in \Sphere$ satisfying \Equation \ref{equ:hull_vertices_equal_all_vertices} for a fixed non-degenerate point set $\PointSet$ as an \emph{admissible axis}.

\subsubsection*{Face Visibility Analysis}

The set of admissible axes forms distinct loci on the unit sphere, which are determined by the face normals of $\ConvHull{\PointSet}$.
Let $\FaceSet := \ConvHullFaces{\PointSet}$ denote the set of outwardly oriented triangular faces of the convex hull $\ConvHull{\PointSet}$.
For a non-degenerate minimal point set, $|\FaceSet| = 6$, and each face $f_j \in \FaceSet$ has a unique outward-pointing unit normal vector $\UnitVec{n}_j \in \Sphere$.

\begin{figure}[t]
	\centering \includegraphics[width=0.72\columnwidth]{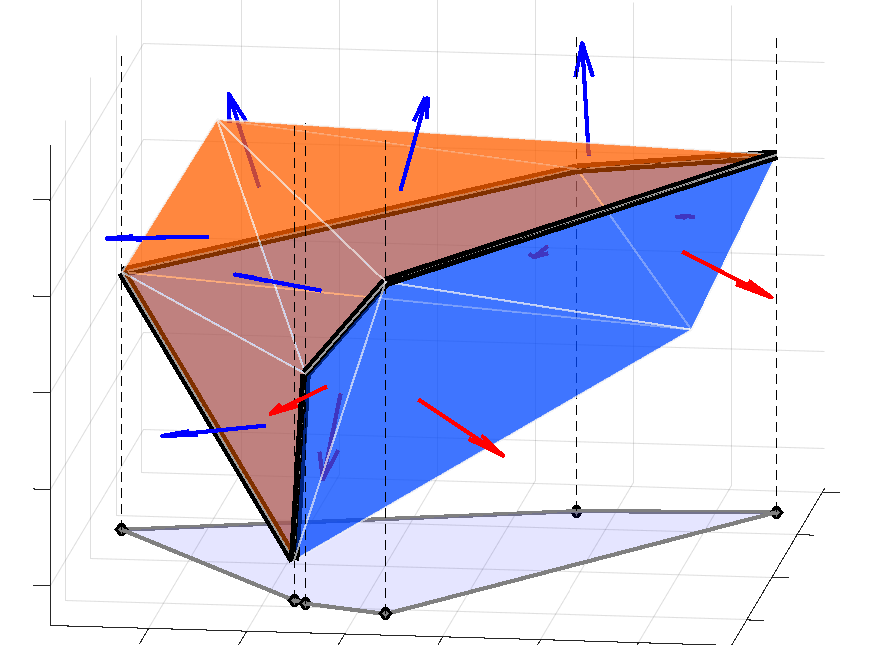}
	\caption{
		Visible and invisible faces of $\ConvHull{\PointSet}$ under the projection $\Projection{z}{\cdots}$ are illustrated in distinct colors.
		Edges shared by both visible and invisible faces are highlighted in thick black.
		The convex hull $\ConvHull{\Projection{z}{\PointSet}}$ is formed by the projection of these edges, and its vertices, $\ConvHullVerts{\Projection{z}{\PointSet}}$, correspond to the endpoints of these edges.
	}
	\label{fig:figure02}
\end{figure}

\begin{definition}[Face Visibility]
	\label{def:face_visibility}
	Let $f_j \in \FaceSet$ be a face with outward-pointing unit normal vector $\UnitVec{n}_j$.
	The face $f_j$ is classified with respect to a viewing direction $\UnitVec{\alpha} \in \Sphere$ as follows:
	\begin{itemize}
		\item \emph{Visible} if $\UnitVec{\alpha} \cdot \UnitVec{n}_j < 0$.
		\item \emph{Invisible} if $\UnitVec{\alpha} \cdot \UnitVec{n}_j > 0$.
		\item At \emph{transition} if $\UnitVec{\alpha} \cdot \UnitVec{n}_j = 0$.
	\end{itemize}
\end{definition}
Since the face visibility test relies on simple inner products, it provides a direct mechanism to verify whether \Equation \ref{equ:hull_vertices_equal_all_vertices} holds for a given direction vector $\UnitVec{\alpha}$, as established in the following two lemmas:
\begin{lemma}[Point on Silhouette]
	The projection of a vertex $\Point{q} \in \PointSet$ of a non-degenerate simplicial convex hull $\ConvHull{\PointSet}$ lies on the silhouette boundary, that is $\Projection{\alpha}{\Point{q}} \in \partial\ConvHull{\Projection{\alpha}{\PointSet}}$, if and only if $\Point{q}$ is a vertex of a face at transition, or is a vertex shared by both a visible and an invisible face.
	Moreover, when no face of $\ConvHull{\PointSet}$ is at transition, $\Projection{\alpha}{\Point{q}} \in \ConvHullVerts{\Projection{\alpha}{\PointSet}}$ if and only if $\Point{q}$ is shared by both a visible and an invisible face.
	\label{lemma:point_on_silhouette_check}
\end{lemma}

\begin{proof}
	Let $\EdgeSet := \ConvHullEdges{\PointSet}$ denote the set of edges of $\ConvHull{\PointSet}$.
	Because the boundary $\partial\ConvHull{\PointSet}$ of a 3D convex polyhedron is a closed 2-manifold surface, each edge in $\EdgeSet$ is incident to exactly two faces of $\ConvHull{\PointSet}$.
	By convexity of $\ConvHull{\PointSet}$, an edge $e_k \in \EdgeSet$ maps onto the silhouette boundary $\partial\ConvHull{\Projection{\alpha}{\PointSet}}$ if and only if its two incident faces do not lie strictly on the same visibility side---that is, at least one incident face is at transition, or one incident face is visible and the other is invisible~\citep{Kettner1997}.
	Consequently, a vertex $\Point{p}_i \in \PointSet$ projects onto $\partial\ConvHull{\Projection{\alpha}{\PointSet}}$ if and only if it is an endpoint of such a silhouette edge, and when no face is at transition, no two adjacent silhouette edges are collinear, so every silhouette vertex $\Point{p}_i$ projects onto an extreme vertex in $\ConvHullVerts{\Projection{\alpha}{\PointSet}}$.
	Conversely, if all faces incident to $\Point{p}_i$ are strictly visible (or all strictly invisible), then the union of those incident triangles forms a neighborhood of $\Point{p}_i$ on $\partial\ConvHull{\PointSet}$ whose orthographic projection covers an open 2D disk around $\Projection{\alpha}{\Point{p}_i}$ in $\Plane{\alpha}$, placing $\Projection{\alpha}{\Point{p}_i} \in \ConvHullInt{\Projection{\alpha}{\PointSet}}$.
	This relationship is illustrated in \Figure \ref{fig:figure02}.
\end{proof}

\subsubsection*{Determining Axes Admissibility}
Applying the point-on-silhouette condition of \Lemma \ref{lemma:point_on_silhouette_check} simultaneously to all five vertices in $\PointSet$ yields the necessary and sufficient face-visibility criterion for axis admissibility:
\begin{lemma}[Face-Visibility Admissibility Criterion]
	A direction vector $\UnitVec{n} \in \Sphere$ is an \emph{admissible axis} for a non-degenerate point set $\PointSet$ if and only if every point $\Point{p}_i \in \PointSet$ is incident to at least one face at transition or to both a visible and an invisible face under the projection $\Projection{n}{\bullet}$.
	\label{coro:axes_admissibility_check}
\end{lemma}
\begin{proof}
	By \Definition \ref{def:admissible_conf} and \Equation \ref{equ:hull_vertices_equal_all_vertices}, $\UnitVec{n}$ is admissible if and only if $\Projection{n}{\Point{p}_i} \in \partial\ConvHull{\Projection{n}{\PointSet}}$ for every $\Point{p}_i \in \PointSet$ (with all five projections forming extreme vertices in $\ConvHullVerts{\Projection{n}{\PointSet}}$ throughout the interior of each admissible region).
	Applying \Lemma \ref{lemma:point_on_silhouette_check} to each vertex $\Point{p}_i \in \PointSet$ completes the proof.
\end{proof}

\subsection{Admissible Axis Loci on the Sphere}

\begin{figure}[!htbp]
	\centering
	\begin{subfigure}[b]{\columnwidth}
		\centering
		\includegraphics[width=0.95\columnwidth]{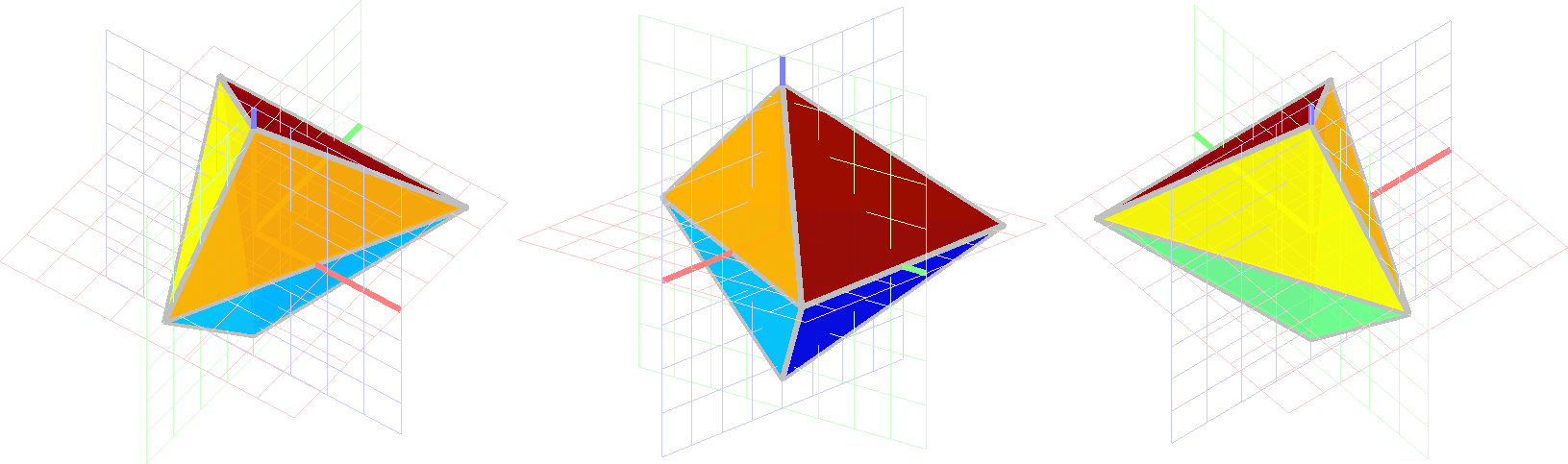}
		\caption{
			A sample minimal point set and its convex hull viewed from multiple perspectives.
		}
		\label{fig:figure03a}
	\end{subfigure}
	\\[4pt]
	\begin{subfigure}[b]{\columnwidth}
		\centering
		\includegraphics[width=0.52\columnwidth]{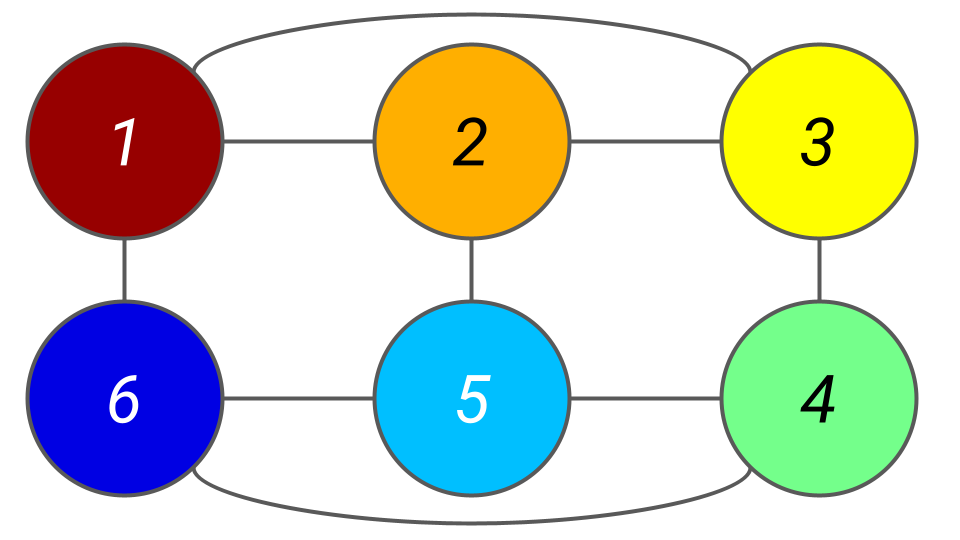}
		\caption{
			Face adjacency graph of the 6-face convex hull.
		}
		\label{fig:figure03b}
	\end{subfigure}
	\caption{
		Illustration of the convex hull of a sample point set alongside its corresponding face adjacency graph.
		For enhanced visual clarity, the faces are color-coded, and these color schemes are consistently applied in subsequent figures where possible.
	}
	\label{fig:figure03}
\end{figure}

The convex hull $\ConvHull{\PointSet}$ of a non-degenerate minimal five-point set is a triangular bipyramid comprising 6 triangular faces, 9 edges, and 5 vertices (two degree-3 apex vertices and three degree-4 equatorial vertices).
For any given direction vector $\UnitVec{\alpha} \in \Sphere$ not lying on a transition circle, between 1 and 5 of these faces are visible simultaneously.
To classify which face combinations satisfy \Lemma \ref{coro:axes_admissibility_check}, we represent the topology of $\ConvHull{\PointSet}$ by its 3-regular face adjacency graph (\Figure \ref{fig:figure03}).
Note that the face numbering in \Figure \ref{fig:figure03b} is arbitrary up to isomorphism: any labeling in which the three faces incident to each degree-3 apex vertex form a 3-cycle in the adjacency graph is equivalent.

\begin{figure}[!htbp]
	\centering
	\includegraphics[width=0.92\columnwidth]{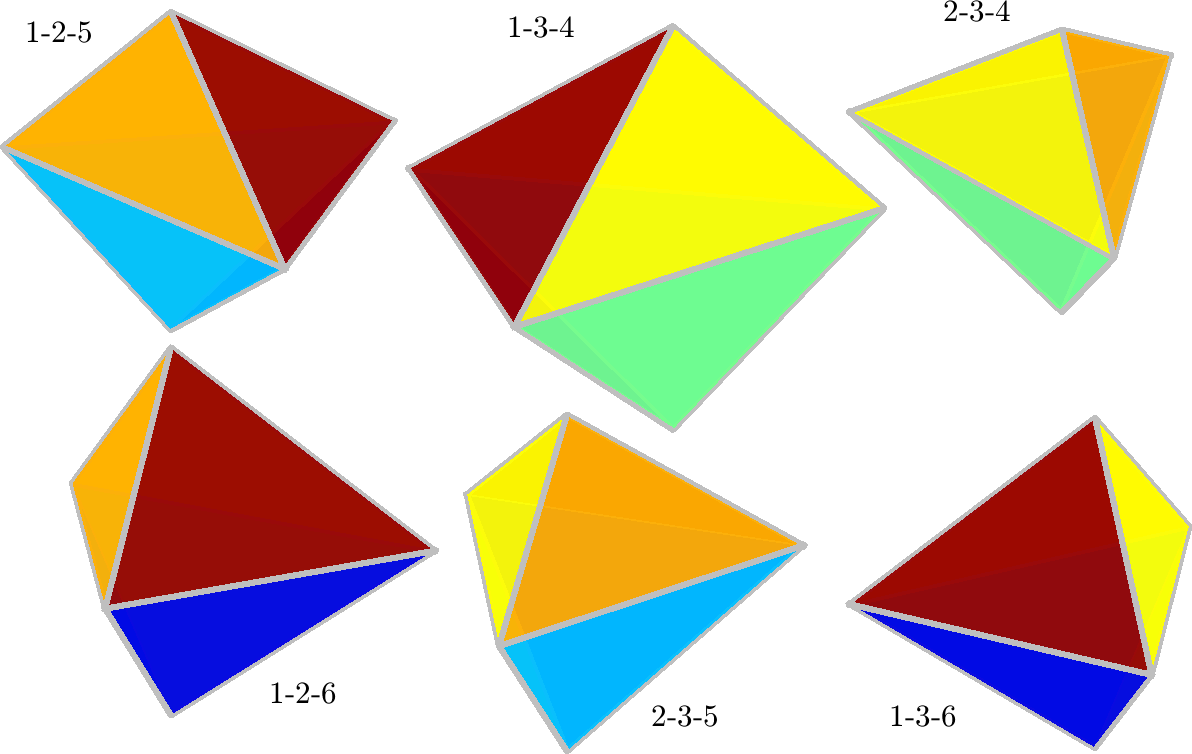}
	\caption{
		Six sample projections from different admissible directions are presented.
		Each case illustrates a distinct triplet of visible faces, ensuring that all five points (vertices) lie on the silhouette.
	}
	\label{fig:figure04}
\end{figure}

Because $\ConvHull{\PointSet}$ is convex, both the subset of visible faces and the subset of invisible faces must induce connected subgraphs in the face adjacency graph (\Figure \ref{fig:figure03b}).
By antipodal symmetry, a face that is visible from $+\UnitVec{\alpha}$ is invisible from $-\UnitVec{\alpha}$ whenever no face is at transition, so a configuration with $k$ visible faces from $+\UnitVec{\alpha}$ corresponds to $6 - k$ visible faces from $-\UnitVec{\alpha}$.
It therefore suffices to examine viewing directions with one, two, or three visible faces:
\begin{itemize}
	\item When 1 face is visible (and 5 faces are invisible), only the 3 vertices of that face project onto the silhouette, while the remaining 2 vertices fall strictly inside the silhouette.
	\item When 2 adjacent faces are visible (and 4 faces are invisible), only their 4 incident vertices project onto the silhouette, while the fifth vertex falls strictly inside the silhouette.
	\item When 3 faces are visible (and 3 faces are invisible), between 3 and 5 vertices project onto the silhouette depending on the subgraph topology of the visible triplet.
\end{itemize}
Consequently, any interior admissible axis must render \emph{exactly three} faces visible and three faces invisible.
The total number of three-element subsets of the 6-face set is $\Comb{6}{3} = 20$.
Pairing each visible triplet with its complementary invisible triplet reduces these 20 subsets to 10 antipodal pairs.
The following lemma characterizes which of these 10 triplet pairs satisfy \Lemma \ref{coro:axes_admissibility_check}:

\begin{lemma}[Inadmissibility of Closed Face Triplets]
	\label{lemma:closed_loop_inadmissible}
	Let $\TripletSet \subset \FaceSet$ with $|\TripletSet| = 3$ be a triplet of visible faces of a non-degenerate 5-point convex hull $\ConvHull{\PointSet}$.
	Then $\TripletSet$ satisfies the silhouette admissibility condition of \Lemma \ref{coro:axes_admissibility_check} if and only if both $\TripletSet$ and its complement $\FaceSet \setminus \TripletSet$ induce connected, cycle-free paths in the face adjacency graph.
	In particular, if $\TripletSet$ forms a closed 3-cycle (loop) around a shared apex vertex, the configuration is inadmissible, and eliminating disconnected and cyclic triplets leaves \emph{exactly six} valid face triplets $\TripletSet_1, \dots, \TripletSet_6$ (and their six antipodal complements).
\end{lemma}
\begin{proof}
	The 3-regular face adjacency graph of the triangular bipyramid (\Figure \ref{fig:figure03b}) is the prism graph $K_3 \,\square\, K_2$, whose two triangular 3-cycles $\{1, 2, 3\}$ and $\{4, 5, 6\}$ correspond to the two degree-3 apex vertices of $\ConvHull{\PointSet}$.
	If the visible triplet $\TripletSet$ is $\{1, 2, 3\}$, all three faces incident to the shared apex vertex are visible while all three faces $\{4, 5, 6\}$ incident to the opposite apex vertex are invisible; by \Lemma \ref{lemma:point_on_silhouette_check}, neither apex vertex is shared by a visible and an invisible face, so both project strictly into $\ConvHullInt{\Projection{\alpha}{\PointSet}}$.
	Of the remaining $10 - 1 = 9$ antipodal triplet pairs of $K_3 \,\square\, K_2$, each valid triplet must pick an adjacent pair of faces from one 3-cycle together with one of the two faces of the other 3-cycle that are adjacent to this pair, so that both $\TripletSet$ and $\FaceSet \setminus \TripletSet$ form connected 3-vertex paths without a closed loop.
	There are $\Comb{3}{2} \times 2 = 6$ such connected, cycle-free triplets $\TripletSet_1, \dots, \TripletSet_6$, for each of which the boundary between $\TripletSet_k$ and $\FaceSet \setminus \TripletSet_k$ is a Hamiltonian 5-cycle of hull edges passing through all 5 vertices of $\PointSet$.
\end{proof}

\begin{figure}[t]
	\centering
	\begin{subfigure}[b]{\columnwidth}
		\centering
		\includegraphics[width=0.80\columnwidth,height=0.22\textheight,keepaspectratio]{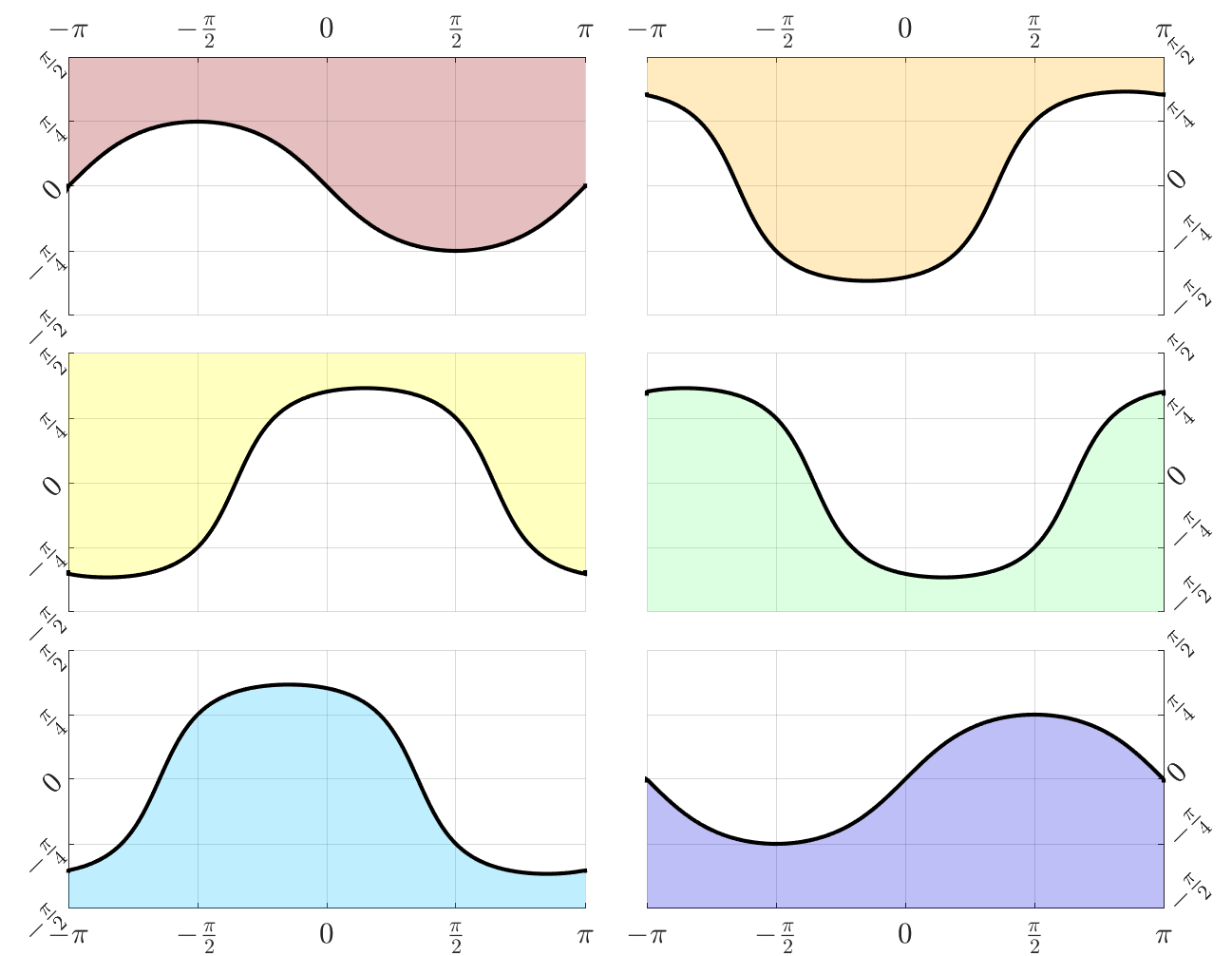}
		\caption{
			Directions from which each face of the sample convex hull, shown in \Figure \ref{fig:figure03a}, is visible are represented on the azimuth-elevation plane.
			The black contours correspond to the great circles, delineating the transition boundaries between visibility and invisibility for each face.
		}
		\label{fig:figure05a}
	\end{subfigure}
	\\[3pt]
	\begin{subfigure}[b]{\columnwidth}
		\centering
		\includegraphics[width=0.80\columnwidth,height=0.22\textheight,keepaspectratio]{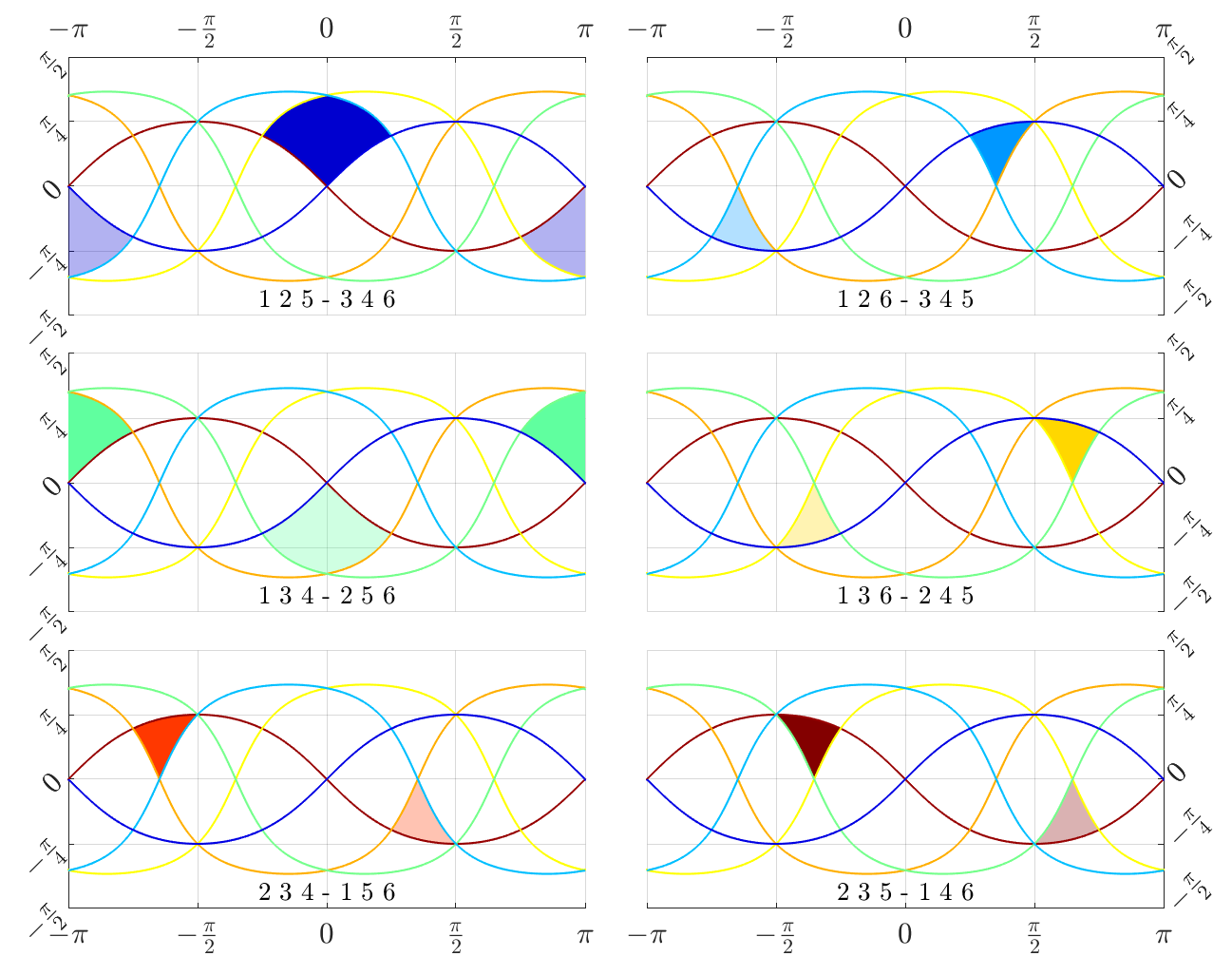}
		\caption{
			Each plot illustrates the regions on the unit sphere from which specific face triplets, as identified in \Figure \ref{fig:figure04}, are visible, while the remaining three faces are invisible.
			The first three digits indicate the indices of the visible faces, and the last three digits represent the indices of the invisible faces.
		}
		\label{fig:figure05b}
	\end{subfigure}
	\\[3pt]
	\begin{subfigure}[b]{\columnwidth}
		\centering
		\includegraphics[width=0.82\columnwidth,height=0.22\textheight,keepaspectratio]{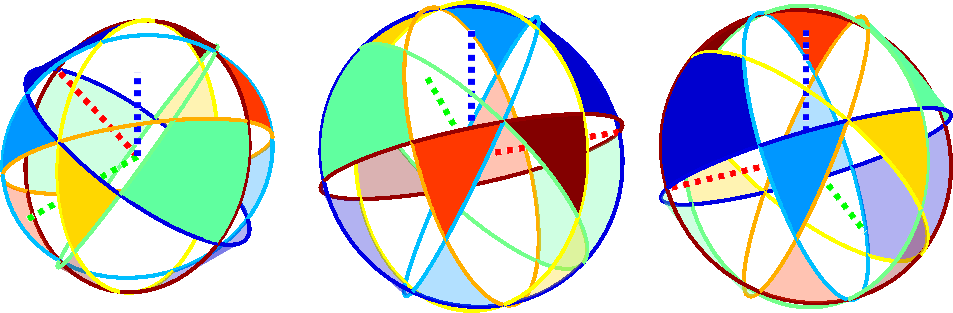}
		\caption{
			All admissible spherical polygonal regions are visualized on a unit sphere.
			Multiple perspectives are provided to enhance the visualization of these regions and their spatial relationships.
		}
		\label{fig:figure05c}
	\end{subfigure}
	\caption{
		Visualization of admissible axes corresponding to the sample convex hull depicted in \Figure \ref{fig:figure03a}.
		These regions are derived based on face visibility criteria and represent the continuum of admissible directions.
	}
	\label{fig:figure05}
\end{figure}

These six valid triplets $\TripletSet_1, \dots, \TripletSet_6$, illustrated in \Figure \ref{fig:figure04}, define the six antipodal pairs of admissible axis regions on the unit sphere (\Figure \ref{fig:figure05}).
Directions that cause one or more faces to enter a transition state form the great-circle boundaries of these admissible spherical regions and are inherently included in the closed hemisphere intersections below.

\subsection{Admissible Spherical Polygons}

The range of directions from which a face $f_j \in \FaceSet$ is visible (or at transition) corresponds to the closed \emph{unit hemisphere} $\Hemisphere_j^- = \{\UnitVec{\alpha} \in \Sphere \mid \UnitVec{\alpha} \cdot \UnitVec{n}_j \le 0\}$, whose bounding great circle $\UnitVec{\alpha} \cdot \UnitVec{n}_j = 0$ is orthogonal to $\UnitVec{n}_j$.
The visibility hemispheres and their transition great circles for the sample hull of \Figure \ref{fig:figure03a} are plotted in the azimuth-elevation coordinate system in \Figure \ref{fig:figure05a}.
When a valid face triplet $\TripletSet_k$ is visible, the condition is \emph{exclusive}: the three faces in $\TripletSet_k$ must lie in $\Hemisphere_j^-$, while the three remaining faces $m \notin \TripletSet_k$ must be occluded, lying in the complementary hemisphere $\Hemisphere_m^+ = \{\UnitVec{\alpha} \in \Sphere \mid \UnitVec{\alpha} \cdot \UnitVec{n}_m \ge 0\}$ oriented \emph{opposite to its visible counterpart}.
Combining \Lemma \ref{coro:axes_admissibility_check} and \Lemma \ref{lemma:closed_loop_inadmissible} yields the main structural theorem for minimal five-point sets:

\begin{theorem}[Six Antipodal Pairs of Admissible Convex Spherical Polygons]
	\label{theorem:six_spherical_polygons}
	Let $\PointSet = \{\Point{p}_1, \dots, \Point{p}_5\} \subset \Real{3}$ be a non-degenerate minimal point set with outward hull face normals $\{\UnitVec{n}_1, \dots, \UnitVec{n}_6\}$ and valid connected, cycle-free face triplets $\{\TripletSet_1, \dots, \TripletSet_6\}$.
	Then the set of all admissible axis directions $\AdmissibleUnion(\PointSet) \subset \Sphere$ satisfying \Equation \ref{equ:hull_vertices_equal_all_vertices} is the union of six antipodal pairs of geodesically convex spherical polygons $\AdmissibleUnion(\PointSet) = \bigcup_{k=1}^6 (\SphPoly_k \cup -\SphPoly_k)$, where each primary region $\SphPoly_k$ is given by the six-hemisphere intersection
	\begin{align}
		\begin{aligned}
			\SphPoly_k & = \left( \bigcap_{j \in \TripletSet_k} \left\{ \UnitVec{\alpha} \in \Sphere \;\middle|\; \UnitVec{\alpha} \cdot \UnitVec{n}_j \le 0 \right\} \right)              \\
			           & \quad \cap \left( \bigcap_{m \notin \TripletSet_k} \left\{ \UnitVec{\alpha} \in \Sphere \;\middle|\; \UnitVec{\alpha} \cdot \UnitVec{n}_m \ge 0 \right\} \right).
		\end{aligned} \label{equ:spherical_polygon_def}
	\end{align}
	In particular, the true axis $\pm\Axis$ of any right circular cylinder passing through $\PointSet$ is guaranteed to lie within $\AdmissibleUnion(\PointSet)$.
\end{theorem}
\begin{proof}
	By \Lemma \ref{coro:axes_admissibility_check} and \Lemma \ref{lemma:closed_loop_inadmissible}, a direction $\UnitVec{\alpha} \in \Sphere$ projects all five vertices of $\PointSet$ onto the silhouette $\partial\ConvHull{\Projection{\alpha}{\PointSet}}$ if and only if the visible faces belong to one of the six connected, cycle-free triplets $\TripletSet_k$ or its antipodal complement $\FaceSet \setminus \TripletSet_k$ (with boundary transition states included by the non-strict inequalities in \Equation \ref{equ:spherical_polygon_def}).
	Because each closed hemisphere in \Equation \ref{equ:spherical_polygon_def} is geodesically convex on $\Sphere$, their intersection $\SphPoly_k$ is a geodesically convex spherical polygon, and replacing $\TripletSet_k$ by $\FaceSet \setminus \TripletSet_k$ negates all six inequalities to yield the antipodal polygon $-\SphPoly_k$.
\end{proof}

The boundary $\partial\SphPoly_k$ of each convex spherical polygon $\SphPoly_k$ consists of a sequence of great-circle arcs lying on the transition circles $\UnitVec{\alpha} \cdot \UnitVec{n}_j = 0$.
The pairwise intersection points of the six transition great circles on $\Sphere$ are given by the normalized cross products of their face normals:
\begin{align}
	\Vector{v}_{ab}^{(\pm)} = \pm \frac{\UnitVec{n}_a \times \UnitVec{n}_b}{\left\| \UnitVec{n}_a \times \UnitVec{n}_b \right\|}, \quad 1 \le a < b \le 6. \label{equ:great_circle_intersections}
\end{align}
An intersection point $\Vector{v}_{ab}^{(\pm)}$ in \Equation \ref{equ:great_circle_intersections} is an actual \emph{vertex} of the spherical polygon $\SphPoly_k$ (an endpoint of its bounding great-circle arcs) if and only if it satisfies all six signed hemisphere inequalities in \Equation \ref{equ:spherical_polygon_def}.
Retaining only those intersection points $\Vector{v}_{ab}^{(\pm)}$ that have non-negative inner products with all six signed normals $\tilde{\Vector{n}}_j$ (where $\tilde{\Vector{n}}_j = -\UnitVec{n}_j$ for $j \in \TripletSet_k$ and $\tilde{\Vector{n}}_j = +\UnitVec{n}_j$ for $j \notin \TripletSet_k$) yields the exact vertex set $\VertexSet_k$ of $\SphPoly_k$ and guarantees that no antipodal vertex pair can coexist within a single polygon $\SphPoly_k$.

Because $\SphPoly_k$ is a proper intersection of hemispheres, a plane through the origin strictly separates $\VertexSet_k$ from the origin.
Consequently, the 3D Euclidean convex hull of $\{\mathbf{0}\} \cup \VertexSet_k$ always includes the origin as an extreme vertex, and the cyclic order of the hull faces incident to the origin directly provides the counterclockwise boundary ordering of the vertices of $\SphPoly_k$~\citep{Kettner1997}.
\Algorithm \ref{alg:constructPolygons} summarizes this construction.

Examples of the resulting polygons are shown in \Figure \ref{fig:figure05b}, where the dark and light-colored regions in each plot represent the antipodal polygons $\SphPoly_k$ and $-\SphPoly_k$.
The complete axis search space $\AdmissibleUnion(\PointSet) = \bigcup_{k=1}^6 (\SphPoly_k \cup -\SphPoly_k)$ is visualized on the unit sphere in \Figure \ref{fig:figure05c}.
Since the number of valid face triplets is fixed at six and constructing each polygon requires only elementary dot and cross products, computing $\AdmissibleUnion(\PointSet)$ incurs minimal computational overhead.

\begin{algorithm}[t]
	\caption{Construct Admissible Convex Spherical Polygons for a Minimal Point Set}
	\label{alg:constructPolygons}
	\begin{algorithmic}[1]
		\Require Non-degenerate 5-point set $\PointSet = \{\Point{p}_1, \dots, \Point{p}_5\} \subset \Real{3}$
		\Ensure Six antipodal pairs of convex spherical polygons $\{\SphPoly_1, \dots, \SphPoly_6\}$ on $\Sphere$

		\State $\hat{\PointSet} \gets \operatorname{PreCondition}(\PointSet)$ via \Equation \ref{equ:aabb_normalization} \Comment{Translate centroid to origin and scale AABB}
		\State $(V, F, \{\UnitVec{n}_1, \dots, \UnitVec{n}_6\}) \gets \operatorname{ConvHull}(\hat{\PointSet})$ \Comment{6 triangular faces and outward normals}
		\State Identify the 6 connected, cycle-free face triplets $\{\TripletSet_1, \dots, \TripletSet_6\}$ from the face adjacency graph
		\For{$k = 1$ \textbf{to} $6$}
		\State Set signed normals $\tilde{\Vector{n}}_j \gets -\UnitVec{n}_j$ for $j \in \TripletSet_k$, and $\tilde{\Vector{n}}_j \gets +\UnitVec{n}_j$ for $j \notin \TripletSet_k$
		\State $\VertexSet_k \gets \emptyset$
		\For{each pair $1 \le a < b \le 6$}
		\For{$\Vector{v} \in \left\{ +\frac{\UnitVec{n}_a \times \UnitVec{n}_b}{\|\UnitVec{n}_a \times \UnitVec{n}_b\|},\; -\frac{\UnitVec{n}_a \times \UnitVec{n}_b}{\|\UnitVec{n}_a \times \UnitVec{n}_b\|} \right\}$}
		\If{$\tilde{\Vector{n}}_j \cdot \Vector{v} \ge 0$ for all $j \in \{1, \dots, 6\}$}
		\State $\VertexSet_k \gets \VertexSet_k \cup \{\Vector{v}\}$
		\EndIf
		\EndFor
		\EndFor
		\State Order $\VertexSet_k$ cyclically around $\sum_{\Vector{v} \in \VertexSet_k} \Vector{v}$ via the 3D convex hull with the origin to form $\SphPoly_k$
		\EndFor
		\State \Return $\{\SphPoly_1, \dots, \SphPoly_6\}$ (and antipodal counterparts $\{-\SphPoly_1, \dots, -\SphPoly_6\}$)
	\end{algorithmic}
\end{algorithm}

\section{Topological Root Isolation}

\subsection{Concyclicity Mapping and Six-Solution Bound}

By \Theorem \ref{theorem:six_spherical_polygons}, the six antipodal pairs of convex spherical polygons $\{\SphPoly_1, -\SphPoly_1, \dots, \SphPoly_6, -\SphPoly_6\}$ guarantee that all five points project onto the vertices of a convex pentagon on $\Plane{u}$.
For a candidate direction $\UnitVec{u} \in \SphPoly_k$ to be an exact cylinder axis, the five projected points $\Projection{u}{\Point{p}_1}, \dots, \Projection{u}{\Point{p}_5}$ must additionally be \emph{concyclic}, meaning that they lie on a common circle in the projection plane $\Plane{u}$.

Operating on the pre-conditioned point set (\Equation \ref{equ:aabb_normalization}), to express this concyclicity condition in a coordinate-free vector form on $\Sphere$, we form the four relative vectors $\Vector{x}_m = \Point{p}_m - \Point{p}_5 \in \Real{3}$ with respect to $\Point{p}_5$ for $m \in \{1, 2, 3, 4\}$, where the three reference vectors $\Vector{x}_1, \Vector{x}_2, \Vector{x}_3$ are ordered to maximize $|\det [\Vector{x}_1, \Vector{x}_2, \Vector{x}_3]|$, and we define the relative span factor $s = \max_{1 \le m \le 4} \|\Vector{x}_m\| > 0$ to render the concyclicity residuals dimensionless.
For any candidate unit axis $\UnitVec{u} \in \Sphere$, the unique circle in $\Plane{u}$ passing through the origin $\Projection{u}{\Point{p}_5} = \mathbf{0}$ and the three projected points $\Projection{u}{\Vector{x}_1}, \Projection{u}{\Vector{x}_2}, \Projection{u}{\Vector{x}_3}$ has its center $\Vector{p}_0(\UnitVec{u}) \in \Real{3}$ determined by the linear system
\begin{align}
	2 \Vector{x}_m^\top \Vector{p}_0(\UnitVec{u}) = \left\| \Vector{x}_m \right\|^2 - \left( \Vector{x}_m^\top \UnitVec{u} \right)^2 \equiv b_m(\UnitVec{u}), \quad m \in \{1, 2, 3\}, \label{equ:circumcenter_system}
\end{align}
together with the orthogonality condition $\UnitVec{u}^\top \Vector{p}_0(\UnitVec{u}) = 0$, while the fifth point $\Projection{u}{\Vector{x}_4}$ lies on the same circle if and only if $2 \Vector{x}_4^\top \Vector{p}_0(\UnitVec{u}) = \|\Vector{x}_4\|^2 - (\Vector{x}_4^\top \UnitVec{u})^2$.
Defining the constant $3 \times 3$ matrix $M = 2 [\Vector{x}_1, \Vector{x}_2, \Vector{x}_3]^\top$ gives $\Vector{p}_0(\UnitVec{u}) = M^{-1} \Vector{b}(\UnitVec{u})$ with $\Vector{b}(\UnitVec{u}) = \Bigl(b_1(\UnitVec{u}), b_2(\UnitVec{u}), b_3(\UnitVec{u})\Bigr)^\top$, which yields the following algebraic characterization and solution bound:

\begin{theorem}[Algebraic Concyclicity Reduction and Six-Solution Bound]
	\label{theorem:concyclicity_six_solutions}
	Let $\PointSet = \{\Point{p}_1, \dots, \Point{p}_5\} \subset \Real{3}$ be a non-degenerate minimal point set with non-coplanar relative vectors $\Vector{x}_1, \Vector{x}_2, \Vector{x}_3$.
	A unit direction $\UnitVec{u} \in \AdmissibleUnion(\PointSet)$ is the axis of a right circular cylinder passing through $\PointSet$ if and only if it is a common zero of the two-component concyclicity mapping $F : \Sphere \to \Real{2}$ given by
	\begin{align}
		F(\UnitVec{u}) = \begin{bmatrix} f_1(\UnitVec{u}) \\ f_2(\UnitVec{u}) \end{bmatrix} = \begin{bmatrix} s^{-2} \left( 2 \Vector{x}_4^\top \Vector{p}_0(\UnitVec{u}) - \|\Vector{x}_4\|^2 + (\Vector{x}_4^\top \UnitVec{u})^2 \right) \\ s^{-1} \left( \UnitVec{u}^\top \Vector{p}_0(\UnitVec{u}) \right) \end{bmatrix} = \mathbf{0}. \label{equ:concyclicity_field}
	\end{align}
	Moreover, on $\Sphere$, $f_1(\UnitVec{u})$ coincides with a homogeneous polynomial of \emph{degree 2 (quadratic)} with even antipodal symmetry $f_1(-\UnitVec{u}) = +f_1(\UnitVec{u})$, and $f_2(\UnitVec{u})$ coincides with a homogeneous polynomial of \emph{degree 3 (cubic)} with odd antipodal symmetry $f_2(-\UnitVec{u}) = -f_2(\UnitVec{u})$.
	Consequently, the number of isolated real right circular cylinder solutions in $\Projective{2}$ satisfies
	\begin{align}
		N_{\mathrm{solutions}} \le \deg(f_1) \times \deg(f_2) = 2 \times 3 = 6. \label{equ:bezout_six}
	\end{align}
\end{theorem}
\begin{proof}
	Since $\Vector{x}_1, \Vector{x}_2, \Vector{x}_3$ are non-coplanar, $M$ is invertible and $\Vector{p}_0(\UnitVec{u}) = M^{-1}\Vector{b}(\UnitVec{u})$ is uniquely defined for every $\UnitVec{u} \in \Sphere$.
	When $f_2(\UnitVec{u}) = 0$, $\Vector{p}_0(\UnitVec{u}) \in \Plane{u}$ satisfies $\|\Projection{u}{\Vector{x}_m} - \Vector{p}_0(\UnitVec{u})\|^2 = \|\Vector{p}_0(\UnitVec{u})\|^2 \equiv \Radius(\UnitVec{u})^2$ for $m \in \{1, 2, 3\}$ by \Equation \ref{equ:circumcenter_system}, and $f_1(\UnitVec{u}) = 0$ is equivalent to $\|\Projection{u}{\Vector{x}_4} - \Vector{p}_0(\UnitVec{u})\|^2 = \Radius(\UnitVec{u})^2$.
	Using the identity $\|\UnitVec{u}\|^2 = 1$ on $\Sphere$ to homogenize $b_m(\UnitVec{u}) = \|\Vector{x}_m\|^2 \|\UnitVec{u}\|^2 - (\Vector{x}_m^\top \UnitVec{u})^2$ shows that $\Vector{p}_0(\UnitVec{u})$ is homogeneous of degree 2 in $\UnitVec{u}$, so $f_1(\UnitVec{u})$ and $f_2(\UnitVec{u})$ are homogeneous polynomials of degrees 2 and 3, respectively.
	On $\Projective{2}$, the common zeroes of $f_1 = 0$ and $f_2 = 0$ form the intersection of a quadratic projective curve and a cubic projective curve; by B\'ezout's theorem, if the two curves share no common component, they intersect in at most $2 \times 3 = 6$ points in $\Projective{2}$, matching the algebraic enumerative bound~\citep{Devillers2003, Lichtblau2012, Buse2016}.
\end{proof}

Geometrically, each equation $f_1(\UnitVec{u}) = 0$ and $f_2(\UnitVec{u}) = 0$ defines a one-dimensional zero-level curve on $\Sphere$, and the exact cylinder axes $\UnitVec{u}^*$ correspond to the intersection points of $\ZeroCurve_1 = \{\UnitVec{u} \in \Sphere \mid f_1(\UnitVec{u}) = 0\}$ and $\ZeroCurve_2 = \{\UnitVec{u} \in \Sphere \mid f_2(\UnitVec{u}) = 0\}$ inside the six admissible spherical polygons.

\subsection{Riemannian Cost and Local Optimization}
\label{sec:cost_optimization}

From the two concyclicity functions $f_1(\UnitVec{u})$ and $f_2(\UnitVec{u})$, we define a non-negative scalar cost function $E : \Sphere \to \Real{}_{\ge 0}$ as
\begin{align}
	E(\UnitVec{u}) = \frac{1}{2} \left\| F(\UnitVec{u}) \right\|^2 = \frac{1}{2} \Bigl( f_1(\UnitVec{u})^2 + f_2(\UnitVec{u})^2 \Bigr). \label{equ:cost_function}
\end{align}
By construction, $E(\UnitVec{u}) = E(-\UnitVec{u}) \ge 0$ for all $\UnitVec{u} \in \Sphere$, and $E(\UnitVec{u}^*) = 0$ if and only if $f_1(\UnitVec{u}^*) = 0$ and $f_2(\UnitVec{u}^*) = 0$, so the global minima with zero cost coincide with the exact cylinder axes.
On the unit sphere (and on the azimuth-elevation plane), for sufficiently small $c > 0$ the level sets $\{\UnitVec{u} \in \Sphere \mid E(\UnitVec{u}) = c\}$ form closed \emph{iso-cost contours (level curves)} locally surrounding each non-degenerate intersection point of $f_1(\UnitVec{u}) = 0$ and $f_2(\UnitVec{u}) = 0$.

Using constant precomputed vectors $\Vector{w} = 2 M^{-\top} \Vector{x}_4$ and $\Vector{z}(\UnitVec{u}) = M^{-\top} \UnitVec{u}$, the ambient Euclidean gradients of $f_1$ and $f_2$ are obtained in closed form as
\begin{align}
	\nabla_{\Real{3}} f_1(\UnitVec{u}) & = s^{-2} \left( -2 \sum_{m=1}^3 w_m (\Vector{x}_m^\top \UnitVec{u}) \Vector{x}_m + 2 (\Vector{x}_4^\top \UnitVec{u}) \Vector{x}_4 \right), \label{equ:grad_f1} \\
	\nabla_{\Real{3}} f_2(\UnitVec{u}) & = s^{-1} \left( \Vector{p}_0(\UnitVec{u}) - 2 \sum_{m=1}^3 z_m(\UnitVec{u}) (\Vector{x}_m^\top \UnitVec{u}) \Vector{x}_m \right), \label{equ:grad_f2}
\end{align}
and projecting onto the tangent plane $T_{\UnitVec{u}}\Sphere = \Plane{u}$ yields the intrinsic spherical gradients $\nabla_{\Sphere} f_i(\UnitVec{u}) = (\mathbf{I}_3 - \UnitVec{u}\UnitVec{u}^\top) \nabla_{\Real{3}} f_i(\UnitVec{u})$ for $i \in \{1, 2\}$.
In any positively oriented (right-handed) local orthonormal tangent basis $\{\UnitVec{e}_1(\UnitVec{u}), \UnitVec{e}_2(\UnitVec{u})\} \subset \Plane{u}$ satisfying $\UnitVec{e}_1(\UnitVec{u}) \times \UnitVec{e}_2(\UnitVec{u}) = \UnitVec{u}$, let
\begin{align}
	J_F(\UnitVec{u}) = \begin{bmatrix} \nabla_{\Sphere} f_1(\UnitVec{u})^\top \UnitVec{e}_1(\UnitVec{u}) & \nabla_{\Sphere} f_1(\UnitVec{u})^\top \UnitVec{e}_2(\UnitVec{u}) \\ \nabla_{\Sphere} f_2(\UnitVec{u})^\top \UnitVec{e}_1(\UnitVec{u}) & \nabla_{\Sphere} f_2(\UnitVec{u})^\top \UnitVec{e}_2(\UnitVec{u}) \end{bmatrix} \in \Real{2 \times 2} \label{equ:jacobian_matrix}
\end{align}
denote the intrinsic Jacobian matrix of $F(\UnitVec{u})$.
The Riemannian gradient of the cost function $E(\UnitVec{u})$ is then $\nabla_{\Sphere} E(\UnitVec{u}) = f_1(\UnitVec{u})\nabla_{\Sphere} f_1(\UnitVec{u}) + f_2(\UnitVec{u})\nabla_{\Sphere} f_2(\UnitVec{u})$.
This formulation provides two local optimization methods on $\Sphere$, updated via the geodesic exponential map $\UnitVec{u}_{t+1} = \cos(\|\boldsymbol{\delta}_t\|)\UnitVec{u}_t + \sin(\|\boldsymbol{\delta}_t\|) \frac{\boldsymbol{\delta}_t}{\|\boldsymbol{\delta}_t\|}$, which we include as reference baseline solvers and for local root polishing:
\begin{enumerate}
	\item \emph{Riemannian Steepest Descent:} Steps along the negative spherical gradient $\boldsymbol{\delta}_{\mathrm{GD}}(\UnitVec{u}) = -\alpha \nabla_{\Sphere} E(\UnitVec{u})$ with backtracking line search across the iso-cost contours of $E(\UnitVec{u})$.
	\item \emph{Riemannian Gauss--Newton:} Steps along the damped Gauss--Newton tangent step (an approximate second-order step using the Gauss--Newton Hessian $J_F^\top J_F$) $\boldsymbol{\delta}_{\mathrm{GN}}(\UnitVec{u}) = -[\UnitVec{e}_1, \UnitVec{e}_2] (J_F^\top J_F + \lambda \mathbf{I}_2)^{-1} J_F^\top F(\UnitVec{u})$.
\end{enumerate}

While these two optimization methods converge rapidly to a root when initialized near one, they cannot serve as the primary global solver for two fundamental reasons.
First, a single admissible spherical polygon $\SphPoly_k$ may contain multiple distinct roots, whereas a single local optimization trajectory launched from the centroid of $\SphPoly_k$ can converge to at most one root.
Second, if $\SphPoly_k$ contains no roots, a local descent trajectory either exits across the polygon boundary $\partial\SphPoly_k$ into an inadmissible region or stalls at a spurious positive-cost stationary point ($\nabla_{\Sphere} E(\UnitVec{u}) = J_F(\UnitVec{u})^\top F(\UnitVec{u}) = \mathbf{0}$ with $F(\UnitVec{u}) \neq \mathbf{0}$); because a non-trivial null vector $F(\UnitVec{u}) \neq \mathbf{0}$ of $J_F(\UnitVec{u})^\top$ requires $J_F(\UnitVec{u})$ to be rank-deficient, every positive-cost stationary point necessarily lies on the singular Jacobian fold locus $\det J_F(\UnitVec{u}) = 0$ where $\nabla_{\Sphere} f_1(\UnitVec{u})$ and $\nabla_{\Sphere} f_2(\UnitVec{u})$ are collinear.

\subsection{Brouwer Degree and Multi-Root Parity}
\label{sec:winding_multiroot}

Each admissible spherical polygon $\SphPoly_k \subset \Sphere$ is contained within a single open hemisphere, is canonically oriented by the outward unit normal $\UnitVec{u}$ of $\Sphere$ (so that its boundary $\partial\SphPoly_k$ is traversed counterclockwise when viewed from outside $\Sphere$, matching \Algorithm \ref{alg:constructPolygons}), and is diffeomorphic to a convex planar polygon via gnomonic projection.
Unlike a tangent vector field on $\Sphere$, the concyclicity mapping $F(\UnitVec{u}) = \Bigl(f_1(\UnitVec{u}), f_2(\UnitVec{u})\Bigr)^\top$ maps the oriented spherical domain $\SphPoly_k \subset \Sphere$ into the fixed target plane $\Real{2}$.
Along any open great-circle edge of $\partial\SphPoly_k$, one triangular face $f_j \in \FaceSet$ is at transition ($\UnitVec{u} \cdot \UnitVec{n}_j = 0$), so its three distinct vertices project onto three collinear points in $\Plane{u}$; because three distinct collinear points cannot lie on a circle of finite radius, no cylinder root can lie on any open edge of $\partial\SphPoly_k$ (and at a polygon vertex $\Vector{v} \in \VertexSet_k$, a root can occur only in the non-generic case where $\Vector{v}$ is parallel to a hull edge so two projected vertices coincide, which is checked directly during vertex seed polishing).
Provided no root lies on the boundary ($\mathbf{0} \notin F(\partial\SphPoly_k)$), we evaluate the topological boundary winding number of the image curve $F(\partial\SphPoly_k) \subset \Real{2} \setminus \{\mathbf{0}\}$ around the origin $\mathbf{0} \in \Real{2}$, which coincides with the Brouwer degree $\deg(F, \SphPoly_k, \mathbf{0})$:
\begin{align}
	\begin{aligned}
		W(\SphPoly_k) & = \deg(F, \SphPoly_k, \mathbf{0}) = \frac{1}{2\pi} \oint_{\partial\SphPoly_k} d\arg F(\UnitVec{u})                                                                                   \\
		              & = \frac{1}{2\pi} \oint_{\partial\SphPoly_k} \frac{f_1(\UnitVec{u})\,df_2(\UnitVec{u}) - f_2(\UnitVec{u})\,df_1(\UnitVec{u})}{f_1(\UnitVec{u})^2 + f_2(\UnitVec{u})^2}.
	\end{aligned} \label{equ:winding_integral}
\end{align}
In practice, \Equation \ref{equ:winding_integral} is evaluated along the oriented boundary segments $[\UnitVec{u}_s, \UnitVec{u}_{s+1}]$ by summing wrapped phase increments $\Delta\theta_s = \operatorname{atan2}\bigl(\det [F(\UnitVec{u}_s),\, F(\UnitVec{u}_{s+1})],\, F(\UnitVec{u}_s)^\top F(\UnitVec{u}_{s+1})\bigr)$ and adaptively bisecting any segment where $|\Delta\theta_s| > \pi/2$ or $\|F(\UnitVec{u}_s)\|$ is small (triggering immediate Gauss--Newton polishing whenever $\|F(\UnitVec{u}_s)\| < \varepsilon_{\mathrm{seed}}$ during internal cell subdivision).
By the additivity of the Brouwer degree, $W(\SphPoly_k)$ equals the sum of the local topological indices $\operatorname{ind}(F, \UnitVec{u}^*)$ of all isolated zeroes $\UnitVec{u}^* \in \operatorname{int}(\SphPoly_k)$.
When $\mathbf{0} \in \Real{2}$ is a regular value of $F|_{\SphPoly_k}$---that is, every interior root $\UnitVec{u}^* \in \operatorname{int}(\SphPoly_k)$ is non-degenerate with $\det J_F(\UnitVec{u}^*) \neq 0$ (transversal intersection of $f_1(\UnitVec{u}) = 0$ and $f_2(\UnitVec{u}) = 0$)---the local index of each root is given by its Jacobian sign $\operatorname{ind}(F, \UnitVec{u}^*) = \operatorname{sgn}\det J_F(\UnitVec{u}^*) \in \{+1, -1\}$, yielding
\begin{align}
	W(\SphPoly_k) = \sum_{\UnitVec{u}^* \in \operatorname{int}(\SphPoly_k),\, F(\UnitVec{u}^*)=\mathbf{0}} \operatorname{sgn}\det J_F(\UnitVec{u}^*), \label{equ:brouwer_degree}
\end{align}
where, under the right-handed tangent orientation $\UnitVec{e}_1(\UnitVec{u}) \times \UnitVec{e}_2(\UnitVec{u}) = \UnitVec{u}$ of \Equation \ref{equ:jacobian_matrix}, the intrinsic spherical Jacobian determinant is given in basis-free vector form by the scalar triple product
\begin{align}
	D(\UnitVec{u}) \equiv \det J_F(\UnitVec{u}) = \UnitVec{u} \cdot \left( \nabla_{\Sphere} f_1(\UnitVec{u}) \times \nabla_{\Sphere} f_2(\UnitVec{u}) \right). \label{equ:jacobian_det}
\end{align}

Although the total number of real cylinder solutions across all six admissible regions is at most 6, the roots are not restricted to one per region: each feasible spherical polygon $\SphPoly_k$ may contain \emph{zero, one, or multiple} real solutions.
For a regular configuration ($\mathbf{0} \notin F(\partial\SphPoly_k)$ and $\det J_F(\UnitVec{u}^*) \neq 0$ at all roots in $\SphPoly_k$), let $n_k^+$ and $n_k^-$ denote the numbers of interior roots with $\det J_F(\UnitVec{u}^*) > 0$ (index $+1$) and $\det J_F(\UnitVec{u}^*) < 0$ (index $-1$), respectively.
Then the total number of roots in $\SphPoly_k$ is $n_k = n_k^+ + n_k^-$, while the boundary winding number measures their net difference $W(\SphPoly_k) = n_k^+ - n_k^-$, which implies the parity relation
\begin{align}
	n_k = \left| W(\SphPoly_k) \right| + 2 m_k, \quad m_k = \min(n_k^+, n_k^-) \in \Integers_{\ge 0}. \label{equ:root_parity}
\end{align}
Moreover, by \Theorem \ref{theorem:concyclicity_six_solutions}, $f_1(-\UnitVec{u}) = +f_1(\UnitVec{u})$ and $f_2(-\UnitVec{u}) = -f_2(\UnitVec{u})$, which implies $\nabla_{\Sphere} f_1(-\UnitVec{u}) = -\nabla_{\Sphere} f_1(\UnitVec{u})$ and $\nabla_{\Sphere} f_2(-\UnitVec{u}) = +\nabla_{\Sphere} f_2(\UnitVec{u})$; substituting into \Equation \ref{equ:jacobian_det} gives $D(-\UnitVec{u}) = (-\UnitVec{u}) \cdot \bigl(-\nabla_{\Sphere} f_1(\UnitVec{u}) \times \nabla_{\Sphere} f_2(\UnitVec{u})\bigr) = +D(\UnitVec{u})$ and hence $W(-\SphPoly_k) = +W(\SphPoly_k)$.
Because $F : \Sphere \to \Real{2}$ maps the closed 2-manifold $\Sphere$ into the non-compact plane $\Real{2}$ and all roots of $F$ are confined to $\AdmissibleUnion(\PointSet)$, the global sum of local degrees over $\Sphere$ vanishes, yielding $2 \sum_{k=1}^6 W(\SphPoly_k) = 0 \implies \sum_{k=1}^6 W(\SphPoly_k) = 0$ and confirming topologically that the total number of regular real solutions $\sum_{k=1}^6 n_k = \sum_{k=1}^6 (|W(\SphPoly_k)| + 2m_k)$ is always even~\citep{Lichtblau2012}.

\begin{theorem}[Boundary Winding Parity and Non-Cancellation under Non-Vanishing Jacobian]
	\label{prop:zero_winding_dipole}
	Let $\SubRegion \subset \SphPoly_k$ be a connected spherical region such that $\mathbf{0} \notin F(\partial\SubRegion)$.
	If $\left| W(\SubRegion) \right| \ge 1$, then $\SubRegion$ contains at least one root of $F(\UnitVec{u}) = \mathbf{0}$.
	Furthermore, if all roots in $\SubRegion$ are non-degenerate ($\det J_F(\UnitVec{u}^*) \neq 0$), then: (i) when $\left| W(\SubRegion) \right| \ge 1$, $\SubRegion$ contains at least $\left| W(\SubRegion) \right|$ distinct roots of the same parity as $\left| W(\SubRegion) \right|$; and (ii) when $W(\SubRegion) = 0$, $\SubRegion$ contains either zero roots ($n(\SubRegion) = 0$) or an even number of roots consisting of equal numbers of $+1$ and $-1$ index roots ($n^+(\SubRegion) = n^-(\SubRegion) = m_{\SubRegion} \ge 1$) separated by the fold locus $D(\UnitVec{u}) = \det J_F(\UnitVec{u}) = 0$.
	In particular, if the Jacobian determinant satisfies $D(\UnitVec{u}) = \det J_F(\UnitVec{u}) \neq 0$ throughout $\SubRegion$, then every root in $\SubRegion$ is automatically non-degenerate with the same local index sign ($m_{\SubRegion} = 0$), so the exact number of roots inside $\SubRegion$ is $n(\SubRegion) = \left| W(\SubRegion) \right|$; consequently, $W(\SubRegion) = 0$ and $D(\UnitVec{u}) \neq 0$ on $\SubRegion$ certify that $\SubRegion$ is strictly root-free ($n(\SubRegion) = 0$).
\end{theorem}
\begin{proof}
	By the Kronecker--Brouwer degree theorem, $W(\SubRegion) = \deg(F, \SubRegion, \mathbf{0}) \neq 0$ guarantees the existence of at least one interior solution $F(\UnitVec{u}^*) = \mathbf{0}$.
	When all interior roots are non-degenerate, \Equation \ref{equ:brouwer_degree} gives $n^+(\SubRegion) - n^-(\SubRegion) = W(\SubRegion)$ and $n(\SubRegion) = n^+(\SubRegion) + n^-(\SubRegion) = |W(\SubRegion)| + 2\min(n^+(\SubRegion), n^-(\SubRegion))$, which implies $n(\SubRegion) \ge |W(\SubRegion)|$, $n(\SubRegion) \equiv |W(\SubRegion)| \pmod 2$, and $n^+(\SubRegion) = n^-(\SubRegion)$ whenever $W(\SubRegion) = 0$.
	(If an isolated real root $\UnitVec{u}^*$ is degenerate, $\det J_F(\UnitVec{u}^*) = 0$, its local index $\operatorname{ind}(F, \UnitVec{u}^*)$ still has the same parity as its algebraic intersection multiplicity by the Eisenbud--Levine--Khimshiashvili theorem, so counting roots with multiplicity preserves $n(\SubRegion) \equiv |W(\SubRegion)| \pmod 2$.)
	If $D(\UnitVec{u}) = \det J_F(\UnitVec{u}) \neq 0$ for all $\UnitVec{u} \in \SubRegion$, then any root $\UnitVec{u}^* \in \SubRegion$ automatically satisfies $\det J_F(\UnitVec{u}^*) \neq 0$.
	Moreover, because $\SubRegion$ is connected and $D(\UnitVec{u})$ is continuous and non-vanishing on $\SubRegion$, the Intermediate Value Theorem ensures that $\operatorname{sgn} D(\UnitVec{u})$ is constant throughout $\SubRegion$.
	Consequently, either $n^-(\SubRegion) = 0$ (if $D > 0$ on $\SubRegion$) or $n^+(\SubRegion) = 0$ (if $D < 0$ on $\SubRegion$), so no opposite-index cancellation can occur ($m_{\SubRegion} = 0$) and $n(\SubRegion) = |n^+(\SubRegion) - n^-(\SubRegion)| = |W(\SubRegion)|$.
	Setting $W(\SubRegion) = 0$ immediately yields $n(\SubRegion) = 0$.
\end{proof}

\subsection{Cell Pruning and Breadth-First Partitioning}
\label{sec:spatial_partitioning}

When a spherical polygon $\SphPoly_k$ exhibits either $\left| W(\SphPoly_k) \right| \ge 2$, or $\left| W(\SphPoly_k) \right| \in \{0, 1\}$ where an additional cancelling $+1/-1$ root pair is not yet excluded, spatial partitioning is required to separate multiple roots or verify whether the region harbors a $+1/-1$ root pair.
We partition $\SphPoly_k$ by connecting its spherical centroid $\UnitVec{c}_k$ to its boundary vertices to form an initial fan of spherical triangles (depth $d = 0$), and recursively subdivide any unresolved spherical triangle $\SubRegion$ into 4 spherical sub-triangles by connecting its geodesic edge midpoints ($d \to d + 1$).

Relying solely on the sign changes of $f_1(\UnitVec{u})$ and $f_2(\UnitVec{u})$ along cell boundaries causes excessive spatial partitioning in root-free regions, because the individual zero curves $f_1(\UnitVec{u}) = 0$ and $f_2(\UnitVec{u}) = 0$ frequently pass through different corners of a spherical cell without intersecting each other.
To cut off spatial partitioning early without unnecessary subdivision, we introduce a hierarchy of auxiliary functions and pruning criteria:

\paragraph{\texorpdfstring{1. Octagonal Envelope ($f_3, f_4$):}{1. Octagonal Envelope (f3, f4):}}
At any true cylinder solution $F(\UnitVec{u}^*) = (0, 0)^\top$, every linear combination of $f_1$ and $f_2$ must also vanish.
We therefore augment $f_1$ and $f_2$ with two diagonal scalar functions rotated by $\pm 45^\circ$:
\begin{align}
	f_3(\UnitVec{u}) = \frac{f_1(\UnitVec{u}) + f_2(\UnitVec{u})}{\sqrt{2}}, \qquad f_4(\UnitVec{u}) = \frac{f_1(\UnitVec{u}) - f_2(\UnitVec{u})}{\sqrt{2}}. \label{equ:octagonal_functions}
\end{align}
Evaluating $f_3$ and $f_4$ requires only two additions per sample point and tightens the four-sided bounding box $[\min f_1, \max f_1] \times [\min f_2, \max f_2]$ in image space into an eight-sided \emph{octagonal convex envelope}.
Whenever at least one of the four functions $\{f_1, f_2, f_3, f_4\}$ remains strictly one-signed across the cell, the origin $(0, 0)^\top$ lies outside the octagonal envelope, which implies $(0, 0)^\top \notin F(\SubRegion)$ (a sufficient, not necessary, exclusion condition).

\paragraph{\texorpdfstring{2. Gradient Curvature Test ($\nabla_{\Sphere} f_m$):}{2. Gradient Curvature Test:}}
To verify that a one-signed function $f_m$ ($m \in \{1, 2, 3, 4\}$) on the boundary of a cell $\SubRegion$ of Euclidean chord radius $r_{\SubRegion} = \max_{\Vector{v} \in \partial\SubRegion} \|\Vector{v} - \UnitVec{c}\|$ does not dip to zero in the interior, we subtract the first-order linear tilt $\nabla_{\Sphere} f_m(\UnitVec{c})^\top (\UnitVec{u}_s - \UnitVec{c})$ at the cell centroid $\UnitVec{c}$ from the boundary samples $\UnitVec{u}_s \in \partial\SubRegion$ to estimate the second-order Hermite--Taylor variation ($\OctEnvelope(r_{\SubRegion}^2)$):
\begin{align}
	q_m(\SubRegion) = \max_{\UnitVec{u}_s \in \partial\SubRegion} \left| f_m(\UnitVec{u}_s) - f_m(\UnitVec{c}) - \nabla_{\Sphere} f_m(\UnitVec{c})^\top (\UnitVec{u}_s - \UnitVec{c}) \right|. \label{equ:hermite_sag}
\end{align}
If $|f_m(\UnitVec{c})| > \|\nabla_{\Sphere} f_m(\UnitVec{c})\| r_{\SubRegion} + c_T q_m(\SubRegion)$ (or if the boundary minimum exceeds the chordwise Hermite sag $\frac{1}{4} c_T q_m(\SubRegion)$ with safety factor $c_T > 1$), then $f_m(\UnitVec{u})$ is declared non-vanishing on $\SubRegion$, and spatial partitioning of $\SubRegion$ is terminated immediately.
Because $q_m(\SubRegion)$ is estimated from finitely many samples, this is a safety-factored exclusion test rather than an interval-rigorous certificate; a rigorous variant is obtained by replacing $c_T q_m(\SubRegion)$ with the a-priori bound $\frac{1}{2} H_m r_{\SubRegion}^2$, where $H_m$ bounds the spherical Hessian of the degree-2 and degree-3 homogeneous polynomials $f_1, f_2$ (and hence of $f_3, f_4$) and follows directly from their coefficient norms.

\paragraph{\texorpdfstring{3. Jacobian Non-Cancellation Test ($D(\UnitVec{u})$):}{3. Jacobian Non-Cancellation Test:}}
When all four functions $f_1, f_2, f_3, f_4$ change sign inside a cell $\SubRegion$, the curves $f_1 = 0$ and $f_2 = 0$ pass close to one another.
By \Theorem \ref{prop:zero_winding_dipole}, if the third scalar function $D(\UnitVec{u}) = \det J_F(\UnitVec{u})$ in \Equation \ref{equ:jacobian_det} is non-vanishing across the connected cell $\SubRegion$, all interior roots must share the same local index sign ($m_{\SubRegion} = 0$), so $n(\SubRegion) = |W(\SubRegion)|$.
Evaluating $D(\UnitVec{u})$ at the cell centroid, vertices, and edge midpoints (reusing the spherical gradients already computed in Equations~\ref{equ:grad_f1}--\ref{equ:grad_f2}), if $D(\UnitVec{u})$ is strictly one-signed beyond its safety-factored quadratic variation bound on $\SubRegion$, then $D(\UnitVec{u})$ is declared non-vanishing on $\SubRegion$, and \Theorem \ref{prop:zero_winding_dipole} yields $n(\SubRegion) = 0$ when $W(\SubRegion) = 0$ and $n(\SubRegion) = 1$ when $|W(\SubRegion)| = 1$ (pruning $\SubRegion$ once its single root has been polished).
\Theorem \ref{prop:zero_winding_dipole} itself is rigorous; only the sample-based verification of $D(\UnitVec{u}) \neq 0$ inherits the same safety-factor caveat as the curvature test above (and admits the same a-priori Hessian-bound upgrade, since $D$ is a polynomial of bounded degree on $\Sphere$).

\paragraph{\texorpdfstring{4. Synchronized BFS and B\'ezout Termination:}{4. Synchronized BFS and Bezout Termination:}}
Rather than partitioning each spherical polygon sequentially via Depth-First Search (DFS) down to maximum depth $d_{\max}$, we advance all six primary polygons $\{\SphPoly_1, \dots, \SphPoly_6\}$ simultaneously in lockstep level-by-level ($d = 0, 1, \dots, d_{\max}$) using \emph{Breadth-First Search (BFS)}.
At each depth $d$, candidate root seeds in active cells are polished via 3--5 steps of Riemannian Gauss--Newton, and each polygon updates its committed count to $c_k = \max\bigl(|W(\SphPoly_k)|,\allowbreak\, |\RootSet_k|\bigr)$, where $|\RootSet_k|$ is the number of distinct roots isolated in $\SphPoly_k$ so far.
Because the global B\'ezout bound (\Equation \ref{equ:bezout_six}) limits the total number of real solutions across all six polygons to at most 6, the remaining root budget available to polygon $\SphPoly_k$ given the commitments $C_{\neq k} = \sum_{j \neq k} c_j$ in the other five polygons is $B_k = \max(|W(\SphPoly_k)|, 6 - C_{\neq k})$.
Applying the parity constraint in \Equation \ref{equ:root_parity} (for regular roots or roots counted with algebraic multiplicity) tightens the maximum possible root capacity of $\SphPoly_k$ to
\begin{align}
	M_k = \left| W(\SphPoly_k) \right| + 2 \left\lfloor \frac{B_k - \left| W(\SphPoly_k) \right|}{2} \right\rfloor. \label{equ:bezout_budget_parity}
\end{align}
As soon as $|\RootSet_k| = M_k$ (and in particular whenever the total committed count across the six polygons reaches $\sum_{k=1}^6 c_k = 6$, or when $6 - C_{\neq k} = 1$ so no $+1/-1$ pair can form in any remaining $W = 0$ polygon), spatial partitioning terminates immediately across all remaining cells (\Algorithm \ref{alg:bfsRootIsolation}).
Finally, by antipodal equivalence, all isolated roots $\UnitVec{u}^*$ in the primary polygons $\SphPoly_k$ are directly negated to populate the antipodal polygons $-\SphPoly_k$ without repeating the search.

\begin{algorithm}[t]
	\caption{Topological Root Isolation via Synchronized Breadth-First Partitioning}
	\label{alg:bfsRootIsolation}
	\begin{algorithmic}[1]
		\Require Primary polygons $\{\SphPoly_1, \dots, \SphPoly_6\}$, concyclicity mapping $F = (f_1, f_2)^\top$, max depth $d_{\max}$
		\Ensure Real cylinder solutions $\RootSet = \{\Cylinder_1, \dots, \Cylinder_m\}$ ($m \le 6$)

		\For{$k = 1$ \textbf{to} $6$}
		\State $W_k \gets W(\SphPoly_k)$ (\Equation \ref{equ:winding_integral}); polish initial seed to set $\RootSet_k$ and $c_k \gets \max(|W_k|, |\RootSet_k|)$
		\State Initialize $\SubQueue_k^{(0)}$ with the spherical fan triangles of $\SphPoly_k$
		\EndFor
		\For{depth $d = 0$ \textbf{to} $d_{\max}$}
		\For{$k = 1$ \textbf{to} $6$}
		\State Update $M_k$ (\Equation \ref{equ:bezout_budget_parity}); \textbf{if} $|\RootSet_k| \ge M_k$ \textbf{then continue}
		\For{each triangle $\SubRegion \in \SubQueue_k^{(d)}$}
		\State Polish seed in $\SubRegion$; update $\RootSet_k, c_k, M_k$
		\If{$d < d_{\max}$, $|\RootSet_k| < M_k$, \textbf{and} $\SubRegion$ is not pruned (\Equation \ref{equ:hermite_sag}, \Theorem \ref{prop:zero_winding_dipole})}
		\State Subdivide $\SubRegion$ into $4$ sub-triangles in $\SubQueue_k^{(d+1)}$
		\EndIf
		\EndFor
		\EndFor
		\State \textbf{if} $\sum_{k=1}^6 c_k = 6$ \textbf{then break} \Comment{B\'ezout $6$-root limit}
		\EndFor
		\State Recover $(\Intercept^*, \Radius^*)$ for each $\UnitVec{u}^* \in \bigcup_{k=1}^6 \RootSet_k$ (Eqs.~\ref{equ:circumcenter_system}, \ref{equ:denormalization}) and \Return $\RootSet$
	\end{algorithmic}
\end{algorithm}

\section{Non-Minimal Sets and Generalized Cylinders}

\subsection{Multi-Subset Spherical Intersection}
\label{sec:non_minimal}

Sampling-based cylinder fitting methods~\citep{Araujo2020, Su2010, Ahmed2014c} generate numerous candidate axis directions across $\Sphere$ and test each hypothesis by fitting a circle to the projected points, which is computationally demanding when the entire sphere must be searched.
As shown in \Figure \ref{fig:figure05b}, the six admissible spherical polygon pairs of a single minimal point set already restrict the search to only a portion of $\Sphere$.
When $N > 5$ points (such as $N = 6, 7, 8, 9,$ or $10$ points) are sampled from the same cylindrical surface, the admissible search space can be contracted much further by intersecting the spherical polygon sets of multiple 5-point subsets.

Specifically, let $\PointSet_N = \{\Point{p}_1, \dots, \Point{p}_N\} \subset \partial\Cylinder$ be a non-minimal set of $N > 5$ points on a cylinder with true axis $\Axis$.
From $\PointSet_N$, there are $M = \Comb{N}{5}$ distinct five-point minimal subsets $\PointSet^{(1)}, \dots, \PointSet^{(M)}$ (for example, $\Comb{6}{5} = 6$, $\Comb{7}{5} = 21$, $\Comb{8}{5} = 56$, $\Comb{9}{5} = 126$, and $\Comb{10}{5} = 252$ minimal subsets).
By \Theorem \ref{theorem:six_spherical_polygons}, each non-degenerate 5-point subset $\PointSet^{(m)}$ yields six antipodal pairs of convex spherical polygons whose union $\AdmissibleUnion(\PointSet^{(m)}) = \bigcup_{k=1}^6 (\SphPoly_{m,k} \cup -\SphPoly_{m,k})$ contains $\pm\Axis$.
Because $\pm\Axis$ lies within the admissible union of \emph{every} 5-point subset simultaneously, whereas the five spurious polygon pairs of distinct subsets generically occupy different locations on $\Sphere$, their spherical intersection prunes spurious branches while always retaining $\pm\Axis$.
Moreover, for nested point sets $\PointSet_N \subset \PointSet_{N+1}$ every 5-point subset of $\PointSet_N$ is also a subset of $\PointSet_{N+1}$, so the intersected region is monotonically non-increasing, $\AdmissibleInter_{N+1} \subseteq \AdmissibleInter_N$; how fast it shrinks around $\pm\Axis$ depends on the spatial distribution of the samples, and the resulting spherical centroid estimator satisfies the following deterministic bound:

\begin{theorem}[Multi-Point Spherical Polygon Intersection and Centroid Error Bound]
	\label{prop:centroid_bound}
	Let $\PointSet_N = \{\Point{p}_1, \dots, \Point{p}_N\} \subset \partial\Cylinder$ ($N > 5$) be a non-minimal point set sampled from a cylinder with axis $\Axis$ such that its 5-point subsets $\PointSet^{(1)}, \dots, \PointSet^{(\Comb{N}{5})}$ are non-degenerate.
	Then the true axis $\pm\Axis$ is contained in the multi-point spherical intersection
	\begin{align}
		\AdmissibleInter_N = \bigcap_{m=1}^{\Comb{N}{5}} \AdmissibleUnion\left( \PointSet^{(m)} \right), \label{equ:multipoint_intersection}
	\end{align}
	and intersecting the specific admissible polygons $\SphPoly_{m, k_m(\Axis)} \in \{\pm\SphPoly_{m,1}, \dots, \pm\SphPoly_{m,6}\}$ containing $\Axis$ from each subset yields the geodesically convex spherical polygon
	\begin{align}
		\AdmissibleInter_N^* = \bigcap_{m=1}^{\Comb{N}{5}} \SphPoly_{m, k_m(\Axis)} \subset \AdmissibleInter_N \label{equ:multipoint_primary_component}
	\end{align}
	with geodesic diameter $\theta_{\mathrm{diam}}(\AdmissibleInter_N^*) = \max_{\UnitVec{u}, \UnitVec{v} \in \AdmissibleInter_N^*} \arccos(\UnitVec{u} \cdot \UnitVec{v})$.
	Furthermore, triangulating $\AdmissibleInter_N^*$ from its vertex hub $\UnitVec{v}_{\mathrm{hub}} = \sum_{i=1}^K \Vector{v}_i / \|\sum_{i=1}^K \Vector{v}_i\|$ into $K$ spherical triangles $\triangle_i = (\UnitVec{v}_{\mathrm{hub}}, \Vector{v}_i, \Vector{v}_{i+1})$ with positive weights $w_i = |\UnitVec{v}_{\mathrm{hub}} \cdot (\Vector{v}_i \times \Vector{v}_{i+1})|$ (six times the volume of the tetrahedron $(\mathbf{0}, \UnitVec{v}_{\mathrm{hub}}, \Vector{v}_i, \Vector{v}_{i+1})$, which approximates the spherical area of $\triangle_i$ for small triangles), the area-weighted spherical centroid
	\begin{align}
		\UnitVec{u}_{\mathrm{cen}}\left(\AdmissibleInter_N^*\right) = \frac{\sum_{i=1}^K w_i \frac{\UnitVec{v}_{\mathrm{hub}} + \Vector{v}_i + \Vector{v}_{i+1}}{\|\UnitVec{v}_{\mathrm{hub}} + \Vector{v}_i + \Vector{v}_{i+1}\|}}{\left\| \sum_{i=1}^K w_i \frac{\UnitVec{v}_{\mathrm{hub}} + \Vector{v}_i + \Vector{v}_{i+1}}{\|\UnitVec{v}_{\mathrm{hub}} + \Vector{v}_i + \Vector{v}_{i+1}\|} \right\|} \in \AdmissibleInter_N^* \label{equ:spherical_centroid}
	\end{align}
	satisfies the deterministic error bound $\arccos(|\UnitVec{u}_{\mathrm{cen}}(\AdmissibleInter_N^*) \cdot \Axis|) \le \theta_{\mathrm{diam}}(\AdmissibleInter_N^*)$ without solving any polynomial or optimization equations.
\end{theorem}
\begin{proof}
	By \Theorem \ref{theorem:six_spherical_polygons}, $\Axis \in \SphPoly_{m, k_m(\Axis)} \subset \AdmissibleUnion(\PointSet^{(m)})$ for every $m \in \{1, \dots, \Comb{N}{5}\}$, which implies $\Axis \in \AdmissibleInter_N^* \subset \AdmissibleInter_N$.
	Because each $\SphPoly_{m, k_m(\Axis)}$ is an intersection of six closed hemispheres (\Equation \ref{equ:spherical_polygon_def}) contained in a single open hemisphere, $\AdmissibleInter_N^*$ in \Equation \ref{equ:multipoint_primary_component} is a finite intersection of $6\Comb{N}{5}$ closed hemispheres and is therefore unconditionally a geodesically convex spherical polygon on $\Sphere$, with a convex positive conical hull in $\Real{3}$.
	Each normalized triangle center lies in $\AdmissibleInter_N^*$, and since $w_i > 0$, their positive linear combination projects radially onto $\UnitVec{u}_{\mathrm{cen}}(\AdmissibleInter_N^*) \in \AdmissibleInter_N^*$.
	Because both $\UnitVec{u}_{\mathrm{cen}}(\AdmissibleInter_N^*)$ and $\Axis$ belong to $\AdmissibleInter_N^*$, the geodesic angle between them cannot exceed $\theta_{\mathrm{diam}}(\AdmissibleInter_N^*)$.
\end{proof}

\begin{figure}[t]
	\centering
	\begin{subfigure}[b]{\columnwidth}
		\centering
		\includegraphics[width=0.68\columnwidth,height=0.22\textheight,keepaspectratio]{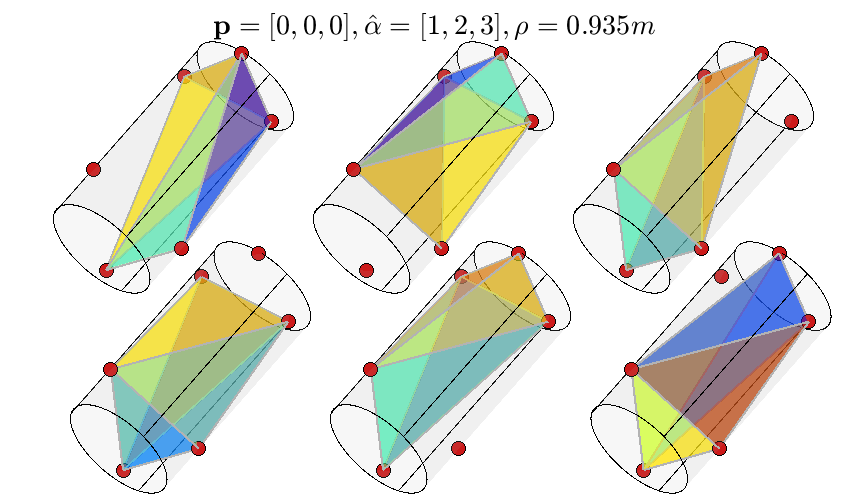}
		\caption{
			Six points sampled from the same cylinder, along with all minimal point set combinations and their corresponding convex hulls.
		}
		\label{fig:figure06a}
	\end{subfigure}
	\\[2pt]
	\begin{subfigure}[b]{\columnwidth}
		\centering
		\includegraphics[width=0.74\columnwidth,height=0.22\textheight,keepaspectratio]{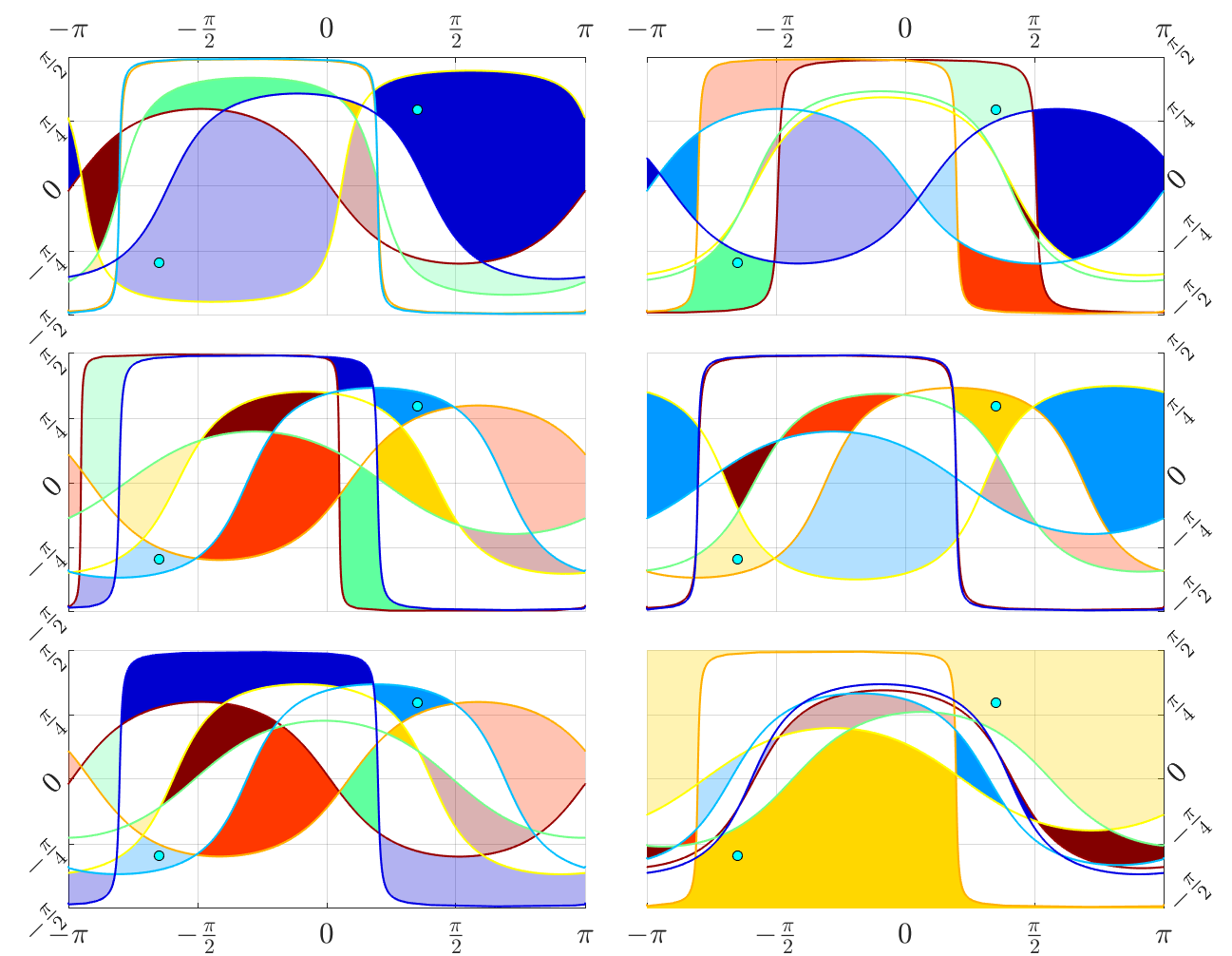}
		\caption{
			Admissible axes are represented as filled spherical polygonal regions on the azimuth-elevation plane.
			The ground-truth cylinder axis is marked in the plots, demonstrating that it lies within one antipodal pair of polygons.
		}
		\label{fig:figure06b}
	\end{subfigure}
	\\[2pt]
	\begin{subfigure}[b]{\columnwidth}
		\centering
		\includegraphics[width=0.74\columnwidth,height=0.22\textheight,keepaspectratio]{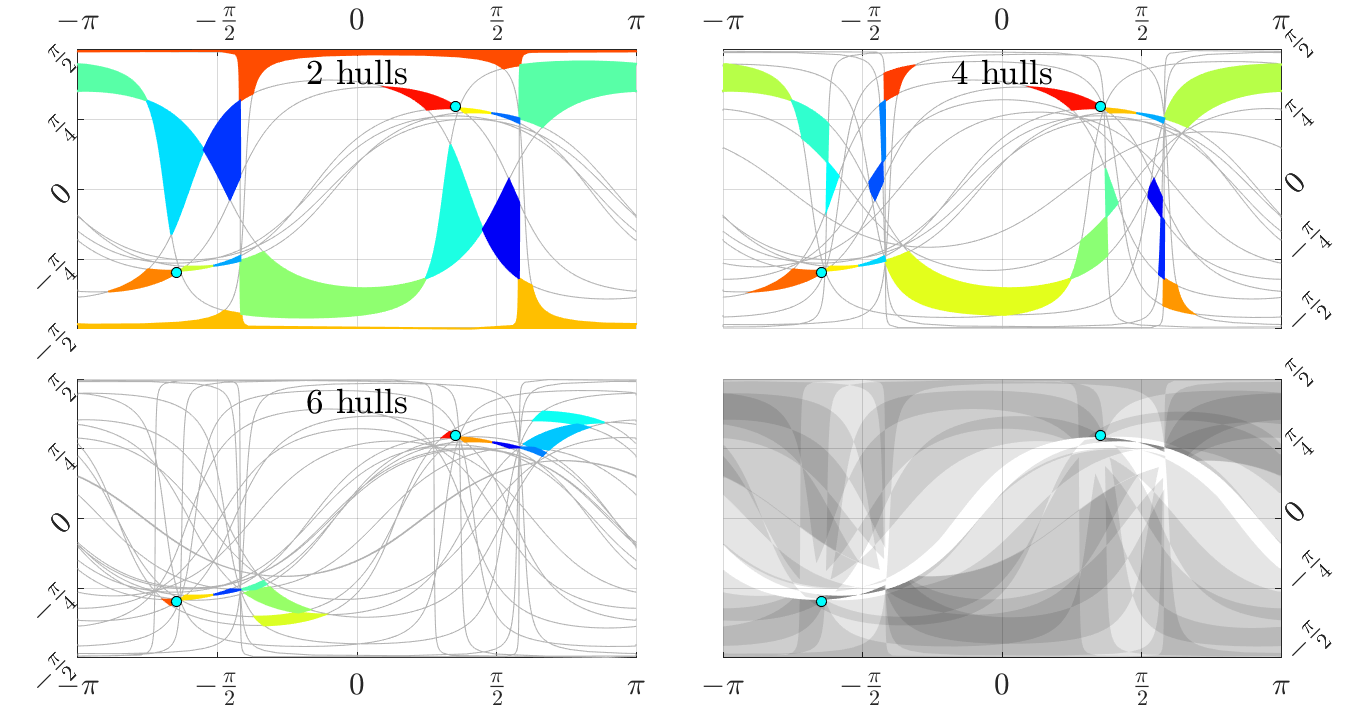}
		\caption{
			The reduction in the search space is shown as more admissible regions from minimal set analyses are intersected.
			The grayscale image illustrates the degree of overlap between individual solutions, where darker regions indicate higher overlap.
		}
		\label{fig:figure06c}
	\end{subfigure}
	\caption{
		Illustration of the effect of combining multiple admissible regions from minimal five-point subsets to refine and narrow the axis search space.
	}
	\label{fig:figure06}
\end{figure}

To illustrate the effect of combining multiple minimal point sets, we sample six points from a cylinder and compute the admissible regions using all $\Comb{6}{5} = 6$ five-element subsets (\Figure \ref{fig:figure06a}).
The admissible regions for each minimal subset are plotted in \Figure \ref{fig:figure06b}, where the ground-truth cylinder axis consistently lies within one antipodal polygon pair in every subset.
\Figure \ref{fig:figure06c} presents the results obtained by intersecting two, four, and all six minimal subsets, demonstrating how the feasible region rapidly contracts on $\Sphere$.

\subsection{Elliptical and Oblique Cylinders}
\label{sec:elliptical_oblique}

A key property of the geometric admissibility criteria developed in Sections 3 and 4 is that \Lemma \ref{lemma:proj_pt_incl}, \Theorem \ref{theorem:degenerate_minimal_set}, \Theorem \ref{theorem:six_spherical_polygons}, and \Algorithm \ref{alg:constructPolygons} rely exclusively on 3D convex hull incidence and 2D silhouette convexity under orthographic projection, rather than on the cross-section being a circle of equal principal radii.
Consequently, both the convex hull degeneracy criterion and the spherical polygon decomposition generalize directly to right elliptical cylinders and to oblique circular and elliptical cylinders.
First, we restate \Definition \ref{def:degenerate_set} for these generalized cylindrical families:

\begin{definition}[Degenerate Point Set for Elliptical and Oblique Cylinders]
	\label{def:degenerate_elliptical_oblique}
	A finite point set $\PointSet \subset \Real{3}$ is said to be \emph{degenerate} (\emph{ill-posed}) with respect to right elliptical (respectively, oblique circular or oblique elliptical) cylinder fitting if no right elliptical (respectively, oblique circular or oblique elliptical) cylinder with positive finite principal semi-axes $a \ge b > 0$ exists whose surface contains all points in $\PointSet$.
	Conversely, $\PointSet$ is \emph{non-degenerate} with respect to that cylinder family if at least one such cylindrical surface exists.
\end{definition}

\begin{theorem}[Planar Affine Invariance for Right Elliptical Cylinders]
	\label{theorem:affine_invariance_elliptical}
	Let $\Cylinder_{\mathrm{ell}}$ be a right elliptical cylinder with unit axis $\Axis \in \Projective{2}$, center $\Intercept \in \Plane{\alpha}$, semi-major and semi-minor axes $a \ge b > 0$, and principal unit axes $\UnitVec{e}_1, \UnitVec{e}_2 \in \Plane{\alpha}$.
	Any 5-point set $\PointSet = \{\Point{p}_1, \dots, \Point{p}_5\} \subset \Real{3}$ whose 3D convex hull $\ConvHull{\PointSet}$ has fewer than 5 vertices (or fewer than 6 triangular faces) is \emph{degenerate} in the sense of \Definition \ref{def:degenerate_elliptical_oblique} (\Algorithm \ref{alg:isDegenerate}).
	Conversely, for any non-degenerate 5-point subset $\PointSet \subset \partial\Cylinder_{\mathrm{ell}}$, the true axis $\pm\Axis$ is guaranteed to lie within the exact same six antipodal pairs of convex spherical polygons $\{\SphPoly_1, -\SphPoly_1, \dots, \SphPoly_6, -\SphPoly_6\}$ constructed by \Algorithm \ref{alg:constructPolygons}, and for any non-minimal point set $\PointSet_N \subset \partial\Cylinder_{\mathrm{ell}}$ ($N \ge 6$), the intersected spherical region $\AdmissibleInter_N$ in \Equation \ref{equ:multipoint_intersection} contains $\pm\Axis$ and is monotonically non-increasing for nested point sets.
\end{theorem}
\begin{proof}
	In the orthogonal plane $\Plane{\alpha}$, the cross-section of $\Cylinder_{\mathrm{ell}}$ is an ellipse, which is the image of the unit circle under the invertible 2D affine transformation $T_{\alpha} : \Vector{u} \mapsto \Intercept + (a \UnitVec{e}_1 \UnitVec{e}_1^\top + b \UnitVec{e}_2 \UnitVec{e}_2^\top)\Vector{u}$.
	Because invertible affine transformations preserve collinearity, half-plane orientations, and strict convex combinations, a point lies on the silhouette boundary $\partial\ConvHull{\Projection{\alpha}{\PointSet}}$ if and only if its preimage under $T_{\alpha}^{-1}$ lies on the convex hull boundary of the corresponding points on the unit circle.
	Since any five distinct points on the unit circle are in strictly convex position, all five projected points of $\Projection{\alpha}{\PointSet}$ must lie on $\partial\ConvHull{\Projection{\alpha}{\PointSet}}$.
	By \Lemma \ref{lemma:proj_pt_incl}, if $\ConvHull{\PointSet}$ has fewer than 5 vertices (or fewer than 6 triangular faces), at least one point projects strictly into $\ConvHullInt{\Projection{n}{\PointSet}}$ for every $\UnitVec{n} \in \Sphere$, so no right elliptical cylinder can pass through $\PointSet$.
	When $\ConvHull{\PointSet}$ has 5 vertices and 6 faces, \Theorem \ref{theorem:six_spherical_polygons} implies that $\pm\Axis \in \AdmissibleUnion(\PointSet) = \bigcup_{k=1}^6 (\SphPoly_k \cup -\SphPoly_k)$ for every 5-point subset, and hence $\pm\Axis \in \AdmissibleInter_N$ for $N \ge 6$.
\end{proof}

Once the generator direction $\Axis \in \Sphere$ is localized within $\AdmissibleInter_N^*$ from a non-minimal point set ($N \ge 7$, since a general elliptical cylinder has 7 degrees of freedom: 2 for $\Axis$ and 5 for the planar ellipse in $\Plane{\alpha}$), both the exact generator axis and the cross-sectional ellipse parameters are recovered.
For any candidate direction $\UnitVec{u} \in \AdmissibleInter_N^*$ with orthonormal basis $\{\UnitVec{b}_1(\UnitVec{u}), \UnitVec{b}_2(\UnitVec{u})\} \subset \Plane{u}$ and 2D projected coordinates $(u_i, v_i) = (\UnitVec{b}_1(\UnitVec{u})^\top \Point{p}_i, \UnitVec{b}_2(\UnitVec{u})^\top \Point{p}_i)$ ($1 \le i \le N$), the projected points on an exact elliptical cylinder satisfy the five-degree-of-freedom homogeneous quadratic conic system
\begin{align}
	c_1 u_i^2 + c_2 u_i v_i + c_3 v_i^2 + c_4 u_i + c_5 v_i + c_6 = 0 \quad (1 \le i \le N), \label{equ:conic_linear_system}
\end{align}
where the coefficient vector $\Vector{c} = (c_1, \dots, c_6)^\top$ is defined up to scale and, after fixing its sign, the quadratic matrix $Q_{\perp} = \begin{bmatrix} c_1 & c_2/2 \\ c_2/2 & c_3 \end{bmatrix} \succ 0$ is positive definite ($c_2^2 - 4c_1c_3 < 0$).
Starting from the spherical centroid $\UnitVec{u}_{\mathrm{cen}}(\AdmissibleInter_N^*)$ as an initial direction inside the contracted polygon $\AdmissibleInter_N^*$, the exact generator axis $\Axis$ for $N \ge 7$ is polished via Riemannian Gauss--Newton on the $(N - 5)$ algebraic conic residuals of \Equation \ref{equ:conic_linear_system} (fixing $\Vector{c}(\UnitVec{u})$ from five reference points and driving the conic residuals of the remaining $N - 5 \ge 2$ points to zero), after which singular value decomposition of \Equation \ref{equ:conic_linear_system} and eigendecomposition of $Q_{\perp}$ yield the center $\Intercept_{\perp} \in \Plane{\alpha}$, principal semi-axes $a \ge b > 0$, orientation angle $\phi$, and minor-axis unit vector $\UnitVec{e}_{\mathrm{minor}} \in \Plane{\alpha}$ in closed form.

\begin{corollary}[Cross-Sectional Duality for Oblique Circular and Elliptical Cylinders]
	\label{coro:oblique_duality}
	By the classical conic and cyclic-section theorems of Dandelin~\citep{Dandelin1822} and Chasles~\citep{Chasles1837}, every infinite oblique circular cylinder of base radius $R > 0$, ruling (axis) direction $\Axis \in \Sphere$, and base-plane unit normal $\UnitVec{n}_{\mathrm{base}}$ (with obliquity angle $\gamma = \arccos(|\UnitVec{n}_{\mathrm{base}} \cdot \Axis|) \in (0, \pi/2)$) has an orthogonal cross-section in $\Plane{\alpha}$ that is an ellipse with semi-major axis $a = R$ and semi-minor axis $b = R \cos\gamma$, and every infinite oblique elliptical cylinder likewise has an elliptical orthogonal cross-section in $\Plane{\alpha}$.
	Consequently, \Algorithm \ref{alg:isDegenerate}, \Algorithm \ref{alg:constructPolygons}, and \Theorem \ref{theorem:affine_invariance_elliptical} apply directly to oblique circular and oblique elliptical cylinders; once the orthogonal ellipse parameters $(a, b, \UnitVec{e}_{\mathrm{minor}})$ in $\Plane{\alpha}$ are determined via \Equation \ref{equ:conic_linear_system}, the oblique circular cylinder parameters are recovered in closed form as
	\begin{align}
		R = a, \quad \gamma = \arccos\!\left(\frac{b}{a}\right), \quad \UnitVec{n}_{\mathrm{base}}^{(\pm)} = \frac{b}{a}\Axis \pm \sqrt{1 - \frac{b^2}{a^2}}\,\UnitVec{e}_{\mathrm{minor}}. \label{equ:oblique_recovery}
	\end{align}
\end{corollary}

\subsection{Geometric Conditioning and Noise Sensitivity}
\label{sec:conditioning_sensitivity}

While our theoretical formulation operates on exact point coordinates, analyzing how small coordinate perturbations affect the 3D convex hull and its spherical polygons explains why distant, well-spread point sets are preferable over tightly packed point sets and characterizes when a sampled configuration is \emph{perturbation-sensitive}.

Let $\PointSet = \{\Point{p}_1, \dots, \Point{p}_5\}$ be a non-degenerate 5-point set with true cylinder axis $\Axis \in \SphPoly_{k^*}$, and suppose each point $\Point{p}_i$ is subjected to a bounded coordinate perturbation $\tilde{\Point{p}}_i = \Point{p}_i + \delta \Point{p}_i$ with $\|\delta \Point{p}_i\| \le \varepsilon_p$.
For each triangular face $f_j = \triangle(\Point{p}_a, \Point{p}_b, \Point{p}_c)$ of $\ConvHull{\PointSet}$ with area $A(f_j)$ and longest edge length $L_{\max}(f_j)$, let $h_{\min}(f_j) = 2 A(f_j) / L_{\max}(f_j)$ denote the minimum altitude of face $f_j$, and let
\begin{align}
	\mu(\PointSet, \Axis) = \min_{1 \le j \le 6} \arcsin\left( \left| \UnitVec{n}_j \cdot \Axis \right| \right) \label{equ:spherical_margin}
\end{align}
denote the spherical boundary margin (the geodesic distance from $\Axis$ to the nearest bounding great circle of $\SphPoly_{k^*}$).
The following lemma provides the altitude lever-arm bound on the perturbation-induced rotation of the great-circle boundaries and gives a sufficient condition for $\Axis$ to remain inside its admissible polygon:

\begin{lemma}[Face-Normal Perturbation Bound and Admissibility Margin]
	\label{lemma:perturbation_margin}
	Under any small coordinate perturbation $\|\delta\Point{p}_i\| \le \varepsilon_p$ that preserves the 6-face combinatorial topology of $\ConvHull{\PointSet}$, the altitude lever-arm bound on the angular tilt $\Delta\theta_{f_j} = \arccos(\UnitVec{n}_j \cdot \tilde{\UnitVec{n}}_j)$ of each outward face normal $\UnitVec{n}_j$ is given to first order in $\varepsilon_p / h_{\min}(f_j)$ by
	\begin{align}
		\sin\left( \Delta\theta_{f_j} \right) \le \min\left( 1,\; \frac{2 \varepsilon_p}{h_{\min}(f_j)} \right) = \min\left( 1,\; \frac{L_{\max}(f_j)}{A(f_j)} \varepsilon_p \right), \label{equ:normal_tilt_bound}
	\end{align}
	and the true axis $\Axis$ is guaranteed to remain within the perturbed admissible spherical polygon $\tilde{\SphPoly}_{k^*}$ whenever $\mu(\PointSet, \Axis) > \max_{1 \le j \le 6} \Delta\theta_{f_j}$.
\end{lemma}
\begin{proof}
	Let $e_{\max}$ be the longest edge of face $f_j = \triangle(\Point{p}_a, \Point{p}_b, \Point{p}_c)$, and let $h_{\min}(f_j) = 2A(f_j)/L_{\max}(f_j)$ be the orthogonal altitude from the opposite vertex to the line supporting $e_{\max}$ (which lower-bounds all three vertex altitudes of $f_j$).
	Perturbing the vertices by at most $\varepsilon_p$ changes the normal displacement between the opposite vertex and the supporting edge $e_{\max}$ along $\UnitVec{n}_j$ by at most $2\varepsilon_p$ over the altitude lever arm $h_{\min}(f_j)$, tilting the supporting plane of $f_j$ (and hence $\UnitVec{n}_j$) by an angle $\Delta\theta_{f_j}$ satisfying $\sin(\Delta\theta_{f_j}) \le \min(1, 2\varepsilon_p / h_{\min}(f_j))$.
	Since each bounding great circle $\UnitVec{\alpha} \cdot \UnitVec{n}_j = 0$ shifts on $\Sphere$ by at most $\Delta\theta_{f_j}$, none of the six great circles can cross $\Axis$ if $\mu(\PointSet, \Axis) > \max_j \Delta\theta_{f_j}$, so the signs of $\Axis \cdot \tilde{\UnitVec{n}}_j$ remain unchanged for all $j \in \{1, \dots, 6\}$.
\end{proof}

Combining \Algorithm \ref{alg:isDegenerate} with \Lemma \ref{lemma:perturbation_margin} classifies any sampled point configuration into one of three geometric conditioning regimes:
\begin{enumerate}
	\item \emph{Ill-Posed (Degenerate):} $\ConvHull{\PointSet}$ has fewer than 5 vertices or 6 faces (or becomes degenerate under perturbation when a vertex lies within $2\varepsilon_p$ of an opposite hull face), admitting no valid cylinder.
	\item \emph{Perturbation-Sensitive:} $\PointSet$ is admissible in the noise-free limit, but exhibits a small face altitude $h_{\min}(f_j)$ (such as packed points, nearly collinear vertices forming sliver triangles, or points clustered along a narrow azimuthal arc or equatorial ring) or a small boundary margin $\mu(\PointSet, \Axis) \lesssim \max_j \Delta\theta_{f_j}$, so that small perturbations shift the great-circle boundaries across $\Axis$ and cause the true solution to be missed.
	\item \emph{Well-Conditioned:} $\PointSet$ has well-separated points both axially and azimuthally with large face altitudes $h_{\min}(f_j)$ across all six faces, ensuring that $\Delta\theta_{f_j}$ remains small and the true cylinder axis stays inside the admissible spherical regions under slight coordinate noise.
\end{enumerate}

\section{Conclusion and Future Work}
\label{sec:conclusion}

In this paper, we proposed a unified geometric and topological framework for reducing the axis search space and isolating exact cylinder solutions from minimal and non-minimal point sets.
For a minimal five-point set, we established a necessary and sufficient convex hull test for silhouette admissibility and proved through face visibility and adjacency cycle analysis that all admissible cylinder axes are confined to six interior-disjoint antipodal pairs of convex spherical polygons on the unit sphere.
This decomposition relies solely on elementary vector operations and three-dimensional convex hull computations of small point sets, both of which are numerically stable and computationally efficient.
Within each admissible spherical polygon, we formulated a two-component concyclicity mapping whose zero-curve intersections determine the up to six real cylinder solutions, and we isolated all zero-, single-, and multi-root branches via boundary contour integration combined with synchronized breadth-first spatial partitioning and auxiliary Jacobian non-cancellation tests.

We further showed that intersecting the admissible spherical polygons across the five-point subsets of non-minimal point sets ($N > 5$) monotonically contracts the feasible search space on the unit sphere while always retaining the true axis, providing a deterministic centroid error bound without requiring an initial guess or surface normal estimation.
Whereas existing sphere-sampling and two-stage methods sample candidate directions exhaustively across the unit sphere and fit circles to projected points~\citep{Araujo2020, Su2010, Ahmed2014c} or depend on local nonlinear optimization, the proposed method remedies these limitations through exact spherical region filtering and topological root isolation.
Moreover, by exploiting planar affine invariance of silhouette convexity and cross-sectional geometric duality, the same spherical polygon framework applies directly to right elliptical cylinders and to oblique circular and elliptical cylinders, while face-altitude conditioning bounds characterize the sensitivity of sampled point configurations under slight coordinate perturbations.
Future work will investigate comprehensive experimental evaluation on synthetic and real-world datasets, as well as extending these spherical feasibility regions and conditioning criteria to large-scale multi-cylinder scene segmentation under heavier sensor noise.
Finally, we provide the source code at \url{https://github.com/ozaslan/MPSCF}.

\section*{Acknowledgments}
This work was supported by the Ankara Y{\i}ld{\i}r{\i}m Beyaz{\i}t University Scientific Research Projects Coordination Unit (AYB\"U BAP) under Project Grant No.~FBG-2023-2497.

\section*{Conflict of Interest Statement}
The author declares no conflict of interest.

\bibliographystyle{unsrtnat}
\bibliography{references}

\begin{thebibliography}{50}
\providecommand{\natexlab}[1]{#1}
\providecommand{\url}[1]{\texttt{#1}}
\expandafter\ifx\csname urlstyle\endcsname\relax
  \providecommand{\doi}[1]{doi: #1}\else
  \providecommand{\doi}{doi: \begingroup \urlstyle{rm}\Url}\fi

\bibitem[Maalek et~al.(2019)Maalek, Lichti, Walker, Bhavnani, and
  Ruwanpura]{Maalek2019a}
Reza Maalek, Derek~D. Lichti, Ryan Walker, Adam Bhavnani, and Janaka~Y.
  Ruwanpura.
\newblock {Extraction of pipes and flanges from point clouds for automated
  verification of pre-fabricated modules in oil and gas refinery projects}.
\newblock \emph{Automation in Construction}, 103:\penalty0 150--167, jul 2019.
\newblock ISSN 09265805.
\newblock \doi{10.1016/j.autcon.2019.03.013}.

\bibitem[Kawashima et~al.(2014)Kawashima, Kanai, and Date]{Kawashima2014jcde}
Kazuaki Kawashima, Satoshi Kanai, and Hiroaki Date.
\newblock {As-built modeling of piping system from terrestrial laser-scanned
  point clouds using normal-based region growing}.
\newblock \emph{Journal of Computational Design and Engineering}, 1\penalty0
  (1):\penalty0 13--26, 2014.
\newblock \doi{10.7315/JCDE.2014.002}.

\bibitem[Lee et~al.(2021)Lee, Lee, and Han]{Lee2021jcde}
Inhwan~Dennis Lee, Ikjin Lee, and Soonhung Han.
\newblock {3D reconstruction of as-built model of plant piping system from
  point clouds and port information}.
\newblock \emph{Journal of Computational Design and Engineering}, 8\penalty0
  (1):\penalty0 195--209, 2021.
\newblock \doi{10.1093/jcde/qwaa072}.

\bibitem[Chida and Masuda(2016)]{Chida2016jcde}
Akisato Chida and Hiroshi Masuda.
\newblock {Reconstruction of polygonal prisms from point-clouds of engineering
  facilities}.
\newblock \emph{Journal of Computational Design and Engineering}, 3\penalty0
  (4):\penalty0 322--329, 2016.
\newblock \doi{10.1016/j.jcde.2016.05.003}.

\bibitem[Vosselman et~al.(2004)Vosselman, Gorte, Sithole, and
  Rabbani]{Vosselman2004}
George Vosselman, Ben Gorte, George Sithole, and Tahir Rabbani.
\newblock {Recognising structure in laser scanner point clouds}.
\newblock \emph{International archives of photogrammetry, remote sensing and
  spatial information sciences}, 46\penalty0 (8):\penalty0 33--38, 2004.
\newblock URL
  \url{https://www.researchgate.net/profile/George-Vosselman/publication/290812094_Recognizing_structure_in_laser_scanning_point_clouds/links/569e20a408ae16fdf07bf7d4/Recognizing-structure-in-laser-scanning-point-clouds.pdf}.

\bibitem[Marshall et~al.(2001)Marshall, Luk{\'{a}}cs, and Martin]{Marshall2001}
David Marshall, Gabor Luk{\'{a}}cs, and Ralph Martin.
\newblock {Robust segmentation of primitives from range data in the presence of
  geometric degeneracy}.
\newblock \emph{IEEE Transactions on Pattern Analysis and Machine
  Intelligence}, 23\penalty0 (3):\penalty0 304--314, 2001.
\newblock ISSN 01628828.
\newblock \doi{10.1109/34.910883}.

\bibitem[Ozaslan et~al.(2018)Ozaslan, Loianno, Keller, Taylor, and
  Kumar]{Ozaslan2018a}
Tolga Ozaslan, Giuseppe Loianno, James Keller, Camillo~J. Taylor, and Vijay
  Kumar.
\newblock {Spatio-Temporally Smooth Local Mapping and State Estimation Inside
  Generalized Cylinders with Micro Aerial Vehicles}.
\newblock \emph{IEEE Robotics and Automation Letters}, 3\penalty0 (4):\penalty0
  4209--4216, 2018.
\newblock ISSN 23773766.
\newblock \doi{10.1109/LRA.2018.2861888}.

\bibitem[Zhang and Singh(2017)]{Zhang2014b}
Ji~Zhang and Sanjiv Singh.
\newblock {Low-drift and real-time lidar odometry and mapping}.
\newblock \emph{Autonomous Robots}, 41\penalty0 (2):\penalty0 401--416, 2017.
\newblock ISSN 15737527.
\newblock \doi{10.1007/s10514-016-9548-2}.
\newblock URL
  \url{https://www.ri.cmu.edu/pub_files/2014/7/Ji_LidarMapping_RSS2014_v8.pdf}.

\bibitem[Ahmed et~al.(2014)Ahmed, Haas, and Haas]{Ahmed2014c}
Mahmoud~Fouad Ahmed, Carl~T. Haas, and Ralph Haas.
\newblock {Automatic Detection of Cylindrical Objects in Built Facilities}.
\newblock \emph{Journal of Computing in Civil Engineering}, 28\penalty0 (3),
  may 2014.
\newblock ISSN 0887-3801.
\newblock \doi{10.1061/(ASCE)CP.1943-5487.0000329}.
\newblock URL
  \url{http://ascelibrary.org/doi/10.1061/%28ASCE%29CP.1943-5487.0000329}.

\bibitem[Rabbani and Heuvel(2011)]{Rabbani2005}
Tahir Rabbani and Van~Den Heuvel.
\newblock {Efficient Hough Transform for Automatic Detection of Cylinders in
  Point Clouds}.
\newblock \emph{ISPRS Workshop on Laser Scanning}, 3\penalty0 (June):\penalty0
  60--65, 2011.
\newblock \doi{10.1.1.118.1736}.
\newblock URL
  \url{http://citeseerx.ist.psu.edu/viewdoc/download?doi=10.1.1.118.1736&rep=rep1&type=pdf}.

\bibitem[Chaperon and Goulette(2001)]{Chaperon2001}
Thomas Chaperon and Francois Goulette.
\newblock {Extracting cylinders in full 3D data using a random sampling method
  and the Gaussian image}.
\newblock \emph{Vmv 2001}, pages 35--42, 2001.
\newblock URL \url{https://hal.archives-ouvertes.fr/hal-01259641}.

\bibitem[Drost and Ilic(2015)]{Drost2015c}
Bertram Drost and Slobodan Ilic.
\newblock {Local Hough Transform for 3D Primitive Detection}.
\newblock In \emph{Proceedings - 2015 International Conference on 3D Vision,
  3DV 2015}, pages 398--406. Institute of Electrical and Electronics Engineers
  Inc., nov 2015.
\newblock ISBN 9781467383325.
\newblock \doi{10.1109/3DV.2015.52}.

\bibitem[Qiu et~al.(2014)Qiu, Zhou, and Neumann]{Qiu2014c}
Rongqi Qiu, Qian-yi Zhou, and Ulrich Neumann.
\newblock {Pipe-Run Extraction and Reconstruction from Point Clouds}.
\newblock In \emph{ECCV}, pages 17--30. Springer International Publishing
  Switzerland, 2014.
\newblock \doi{10.1007/978-3-319-10578-9_2}.
\newblock URL \url{http://link.springer.com/10.1007/978-3-319-10578-9_2}.

\bibitem[Liang et~al.(2012)Liang, Litkey, Hyypp{\"{a}}, Kaartinen, Vastaranta,
  and Holopainen]{liang.holopainen_itgrs12}
Xinlian Liang, Paula Litkey, Juha Hyypp{\"{a}}, Harri Kaartinen, Mikko
  Vastaranta, and Markus Holopainen.
\newblock {Automatic stem mapping using single-scan terrestrial laser
  scanning}.
\newblock \emph{IEEE Transactions on Geoscience and Remote Sensing},
  50\penalty0 (2):\penalty0 661--670, feb 2012.
\newblock ISSN 01962892.
\newblock \doi{10.1109/TGRS.2011.2161613}.
\newblock URL
  \url{http://ieeexplore.ieee.org/lpdocs/epic03/wrapper.htm?arnumber=5991946}.

\bibitem[Lichtblau(2007)]{Lichtblau2007}
Daniel Lichtblau.
\newblock {Cylinders through five points: Complex and real enumerative
  geometry}.
\newblock In \emph{Lecture Notes in Computer Science (including subseries
  Lecture Notes in Artificial Intelligence and Lecture Notes in
  Bioinformatics)}, volume 4869 LNAI, pages 80--97. 2007.
\newblock ISBN 354077355X.
\newblock \doi{10.1007/978-3-540-77356-6_6}.
\newblock URL \url{http://dx.doi.org/10.1007/978-3-540-77356-6_6}.

\bibitem[Lichtblau(2012)]{Lichtblau2012}
Daniel Lichtblau.
\newblock {Cylinders Through Five Points: Computational Algebra and Geometry}.
\newblock \emph{Journal of Mathematics Research}, 4\penalty0 (6):\penalty0
  65--83, nov 2012.
\newblock ISSN 1916-9795.
\newblock \doi{10.5539/jmr.v4n6p65}.
\newblock URL
  \url{http://www.ccsenet.org/journal/index.php/jmr/article/view/22480}.

\bibitem[Beder and F{\"{o}}rstner(2006)]{Beder2006}
Christian Beder and Wolfgang F{\"{o}}rstner.
\newblock {Direct Solutions for Computing Cylinders from Minimal Sets of 3D
  Points}.
\newblock In \emph{Lecture Notes in Computer Science}, volume 3951 LNCS, pages
  135--146. Springer, Graz, Austria, 2006.
\newblock ISBN 3540338322.
\newblock \doi{10.1007/11744023_11}.
\newblock URL \url{https://link.springer.com/chapter/10.1007/11744023_11}.

\bibitem[Al-Subaihi(2017)]{Al-Subaihi2017c}
I.~A. Al-Subaihi.
\newblock {Orthogonal least squares fitting with cylinders}.
\newblock \emph{International Journal of Computer Mathematics}, 94\penalty0
  (4):\penalty0 841--851, apr 2017.
\newblock ISSN 0020-7160.
\newblock \doi{10.1080/00207160.2016.1149576}.
\newblock URL
  \url{https://www.tandfonline.com/doi/full/10.1080/00207160.2016.1149576}.

\bibitem[Devillers et~al.(2003)Devillers, Mourrain, Preparata, and
  Trebuchet]{Devillers2003}
Olivier Devillers, Bernard Mourrain, Franco~P. Preparata, and Philippe
  Trebuchet.
\newblock {Circular cylinders through four or five points in space}.
\newblock \emph{Discrete and Computational Geometry}, 29\penalty0 (1):\penalty0
  83--104, 2003.
\newblock ISSN 01795376.
\newblock \doi{10.1007/s00454-002-2811-7}.
\newblock URL \url{https://hal.inria.fr/inria-00072427/}.

\bibitem[Bus{\'{e}} et~al.(2016)Bus{\'{e}}, Galligo, and Zhang]{Buse2016}
Laurent Bus{\'{e}}, Andr{\'{e}} Galligo, and Jiajun Zhang.
\newblock {Extraction of cylinders and cones from minimal point sets}.
\newblock \emph{Graphical Models}, 86:\penalty0 1--12, jul 2016.
\newblock ISSN 15240703.
\newblock \doi{10.1016/j.gmod.2016.05.003}.
\newblock URL
  \url{http://linkinghub.elsevier.com/retrieve/pii/S152407031630008X}.

\bibitem[Birdal et~al.(2020)Birdal, Busam, Navab, Ilic, and Sturm]{Birdal2020}
Tolga Birdal, Benjamin Busam, Nassir Navab, Slobodan Ilic, and Peter Sturm.
\newblock {Generic Primitive Detection in Point Clouds Using Novel Minimal
  Quadric Fits}.
\newblock \emph{IEEE Transactions on Pattern Analysis and Machine
  Intelligence}, 42\penalty0 (6):\penalty0 1333--1347, jun 2020.
\newblock ISSN 19393539.
\newblock \doi{10.1109/TPAMI.2019.2900309}.

\bibitem[Laguerre(1879)]{Laguerre1879}
Edmond Laguerre.
\newblock {Sur la courbe envelopp{\'e}e par les axes des coniques qui passent
  par quatre points donn{\'e}s et sur les axes des surfaces de r{\'e}volution
  du second ordre qui passent par cinq points donn{\'e}s}.
\newblock \emph{Nouvelles Annales de Math{\'e}matiques}, 18:\penalty0 206--218,
  1879.
\newblock URL \url{http://www.numdam.org/item/NAM_1879_2_18__206_1/}.

\bibitem[Devillers(2003)]{Devillers2003b}
Olivier Devillers.
\newblock {The Number of Cylindrical Shells}.
\newblock \emph{Discrete \& Computational Geometry}, 30\penalty0 (3):\penalty0
  453--458, 2003.
\newblock \doi{10.1007/s00454-003-2818-8}.
\newblock URL \url{https://doi.org/10.1007/s00454-003-2818-8}.

\bibitem[Zsombor-Murray and El~Fashny(2006)]{ZsomborMurray2006}
Paul~J. Zsombor-Murray and Sawsan El~Fashny.
\newblock {A Cylinder of Revolution on Five Points}.
\newblock \emph{Journal for Geometry and Graphics}, 10\penalty0 (2):\penalty0
  207--213, 2006.
\newblock URL \url{https://www.heldermann-verlag.de/jgg/jgg10/j10h2zsom.pdf}.

\bibitem[Gfrerrer and Zsombor-Murray(2009)]{Gfrerrer2009}
Anton Gfrerrer and Paul~J. Zsombor-Murray.
\newblock {Quadrics of Revolution on Given Points}.
\newblock \emph{Journal for Geometry and Graphics}, 13\penalty0 (2):\penalty0
  131--144, 2009.
\newblock URL \url{https://hal.science/hal-04061222}.

\bibitem[Gallet et~al.(2015)Gallet, Schicho, and Nawratil]{Gallet2015}
Matteo Gallet, Josef Schicho, and Georg Nawratil.
\newblock {M{\"o}bius Photogrammetry}.
\newblock \emph{Journal of Geometry}, 106\penalty0 (3):\penalty0 421--439,
  2015.
\newblock \doi{10.1007/s00022-014-0255-x}.
\newblock URL \url{https://doi.org/10.1007/s00022-014-0255-x}.

\bibitem[Dandelin(1822)]{Dandelin1822}
Germinal~Pierre Dandelin.
\newblock {M{\'e}moire sur quelques propri{\'e}t{\'e}s remarquables de la
  focale parabolique}.
\newblock \emph{Nouveaux M{\'e}moires de l'Acad{\'e}mie Royale des Sciences et
  Belles-Lettres de Bruxelles}, 2:\penalty0 171--200, 1822.

\bibitem[Chasles(1837)]{Chasles1837}
Michel Chasles.
\newblock \emph{{Aper{\c{c}}u historique sur l'origine et le d{\'e}veloppement
  des m{\'e}thodes en g{\'e}om{\'e}trie, particulièrement de celles qui se
  rapportent {\`a} la g{\'e}om{\'e}trie moderne}}.
\newblock M. Hayez, Brussels, 1837.

\bibitem[Chaperon and Goulette(2003)]{Chaperon2003}
Thomas Chaperon and Francois Goulette.
\newblock {A note on the construction of right circular cylinders through five
  3D points}.
\newblock Technical report, MINES ParisTech., 2003.
\newblock URL \url{https://hal.archives-ouvertes.fr/hal-01259643}.

\bibitem[Ara{\'{u}}jo and Oliveira(2020)]{Araujo2020}
Abner~M.C. Ara{\'{u}}jo and Manuel~M. Oliveira.
\newblock {Connectivity-based cylinder detection in unorganized point clouds}.
\newblock \emph{Pattern Recognition}, 100:\penalty0 107161, apr 2020.
\newblock ISSN 00313203.
\newblock \doi{10.1016/j.patcog.2019.107161}.

\bibitem[Su and Bethel(2010)]{Su2010}
Yun-ting Su and James~S. Bethel.
\newblock {Detection and Robust Estimation of Cylinder}.
\newblock In \emph{ASPRS Conference}, volume~2, pages 887--893, 2010.
\newblock ISBN 9781617389160.

\bibitem[Nurunnabi et~al.(2017)Nurunnabi, Sadahiro, and
  Lindenbergh]{Nurunnabi2017c}
Abdul Nurunnabi, Yukio Sadahiro, and Roderik Lindenbergh.
\newblock {Robust cylinder fitting in three-dimensional point cloud data}.
\newblock In \emph{International Archives of the Photogrammetry, Remote Sensing
  and Spatial Information Sciences - ISPRS Archives}, volume~42, pages 63--70.
  International Society for Photogrammetry and Remote Sensing, may 2017.
\newblock \doi{10.5194/isprs-archives-XLII-1-W1-63-2017}.

\bibitem[Nurunnabi et~al.(2019)Nurunnabi, Sadahiro, Lindenbergh, and
  Belton]{Nurunnabi2019a}
Abdul Nurunnabi, Yukio Sadahiro, Roderik Lindenbergh, and David Belton.
\newblock {Robust cylinder fitting in laser scanning point cloud data}.
\newblock \emph{Measurement: Journal of the International Measurement
  Confederation}, 138:\penalty0 632--651, may 2019.
\newblock ISSN 02632241.
\newblock \doi{10.1016/j.measurement.2019.01.095}.
\newblock URL
  \url{https://linkinghub.elsevier.com/retrieve/pii/S0263224119301046}.

\bibitem[Tran et~al.(2015)Tran, Cao, and Laurendeau]{Tran2015}
Trung~Thien Tran, Van~Toan Cao, and Denis Laurendeau.
\newblock {Extraction of cylinders and estimation of their parameters from
  point clouds}.
\newblock \emph{Computers and Graphics (Pergamon)}, 46:\penalty0 345--357,
  2015.
\newblock ISSN 00978493.
\newblock \doi{10.1016/j.cag.2014.09.027}.

\bibitem[Shakarji(1998)]{Shakarji1998}
Craig~M. Shakarji.
\newblock {Least-Squares Fitting Algorithms of the {NIST} Algorithm Testing
  System}.
\newblock \emph{Journal of Research of the National Institute of Standards and
  Technology}, 103\penalty0 (6):\penalty0 633--641, 1998.
\newblock \doi{10.6028/jres.103.043}.
\newblock URL \url{https://doi.org/10.6028/jres.103.043}.

\bibitem[Shakarji and Srinivasan(2018)]{Shakarji2018}
Craig~M. Shakarji and Vijay Srinivasan.
\newblock {Optimality Conditions for Constrained Least-Squares Fitting of
  Circles, Spheres, and Cylinders in Coordinate Metrology}.
\newblock \emph{Journal of Computing and Information Science in Engineering},
  18\penalty0 (3):\penalty0 031005, 2018.
\newblock \doi{10.1115/1.4039583}.
\newblock URL \url{https://doi.org/10.1115/1.4039583}.

\bibitem[Lee and Bo(2016)]{Lee2016jcde}
Kai~Wah Lee and Pengbo Bo.
\newblock {Feature curve extraction from point clouds via developable strip
  intersection}.
\newblock \emph{Journal of Computational Design and Engineering}, 3\penalty0
  (2):\penalty0 102--111, 2016.
\newblock \doi{10.1016/j.jcde.2015.07.001}.

\bibitem[Mineo et~al.(2019)Mineo, Pierce, and Summan]{Mineo2019jcde}
Carmelo Mineo, Stephen~Gareth Pierce, and Rahul Summan.
\newblock {Novel algorithms for 3D surface point cloud boundary detection and
  edge reconstruction}.
\newblock \emph{Journal of Computational Design and Engineering}, 6\penalty0
  (1):\penalty0 81--91, 2019.
\newblock \doi{10.1016/j.jcde.2018.02.001}.

\bibitem[Li et~al.(2019)Li, Sung, Dubrovina, Yi, and Guibas]{Li2019}
Lingxiao Li, Minhyuk Sung, Anastasia Dubrovina, Li~Yi, and Leonidas~J. Guibas.
\newblock {Supervised fitting of geometric primitives to 3D point clouds}.
\newblock In \emph{Proceedings of the IEEE Computer Society Conference on
  Computer Vision and Pattern Recognition}, volume 2019-June, pages 2647--2655.
  IEEE Computer Society, jun 2019.
\newblock ISBN 9781728132938.
\newblock \doi{10.1109/CVPR.2019.00276}.

\bibitem[Romanengo et~al.(2022)Romanengo, Raffo, Biasotti, Falcidieno, Fotis,
  Romanelis, Psatha, Moustakas, Sipiran, Nguyen, Chu, Nguyen-Ngoc, Vo, To,
  Nguyen, Le-Pham, Nguyen, Tran, Qie, and Anwer]{Romanengo2022}
Chiara Romanengo, Andrea Raffo, Silvia Biasotti, Bianca Falcidieno, Vlassis
  Fotis, Ioannis Romanelis, Eleftheria Psatha, Konstantinos Moustakas, Ivan
  Sipiran, Quang-Thuc Nguyen, Chi-Bien Chu, Khoi-Nguyen Nguyen-Ngoc, Dinh-Khoi
  Vo, Tuan-An To, Nham-Tan Nguyen, Nhat-Quynh Le-Pham, Hai-Dang Nguyen,
  Minh-Triet Tran, Yifan Qie, and Nabil Anwer.
\newblock {{SHREC} 2022: Fitting and recognition of simple geometric primitives
  on point clouds}.
\newblock \emph{Computers \& Graphics}, 107:\penalty0 32--49, 2022.
\newblock \doi{10.1016/j.cag.2022.07.004}.
\newblock URL \url{https://doi.org/10.1016/j.cag.2022.07.004}.

\bibitem[Hilbig et~al.(2023)Hilbig, Vogt, Holtzhausen, and
  Paetzold]{Hilbig2023jcde}
Arthur Hilbig, Lucas Vogt, Stefan Holtzhausen, and Kristin Paetzold.
\newblock {Enhancing three-dimensional convolutional neural network-based
  geometric feature recognition for adaptive additive manufacturing: a signed
  distance field data approach}.
\newblock \emph{Journal of Computational Design and Engineering}, 10\penalty0
  (3):\penalty0 992--1009, 2023.
\newblock \doi{10.1093/jcde/qwad027}.

\bibitem[Moradi et~al.(2021)Moradi, Laurendeau, and Gosselin]{Moradi2021}
Saed Moradi, Denis Laurendeau, and Cl{\'e}ment Gosselin.
\newblock {Multiple Cylinder Extraction from Organized Point Clouds}.
\newblock \emph{Sensors}, 21\penalty0 (22):\penalty0 7630, 2021.
\newblock \doi{10.3390/s21227630}.
\newblock URL \url{https://doi.org/10.3390/s21227630}.

\bibitem[Lu et~al.(2022)Lu, Mao, Dai, Li, and Su]{Lu2022}
Zexin Lu, Wei Mao, Yuchao Dai, Wanlong Li, and Zhi Su.
\newblock {Slicing-Tracking-Detection: Simultaneous Multi-Cylinder Detection
  From Large-Scale and Complex Point Clouds}.
\newblock \emph{IEEE Transactions on Visualization and Computer Graphics},
  28\penalty0 (12):\penalty0 4172--4185, 2022.
\newblock \doi{10.1109/TVCG.2021.3082572}.
\newblock URL \url{https://doi.org/10.1109/TVCG.2021.3082572}.

\bibitem[Cao(2025)]{Cao2025}
G.~Cao.
\newblock {Automated detection of cylindrical structures in complex pipelines
  using iterative point cloud segmentation and high-precision fitting}.
\newblock \emph{Scientific Reports}, 15:\penalty0 45535, 2025.
\newblock \doi{10.1038/s41598-025-30323-8}.
\newblock URL \url{https://doi.org/10.1038/s41598-025-30323-8}.

\bibitem[Verhoeven et~al.(2025)Verhoeven, Raumonen, and
  {\AA}kerblom]{Verhoeven2025}
Vincent~B. Verhoeven, Pasi Raumonen, and Markku {\AA}kerblom.
\newblock {Fitting Geometric Shapes to Fuzzy Point Cloud Data}.
\newblock \emph{Journal of Imaging}, 11\penalty0 (1):\penalty0 7, 2025.
\newblock \doi{10.3390/jimaging11010007}.
\newblock URL \url{https://doi.org/10.3390/jimaging11010007}.

\bibitem[Zhang et~al.(2026)Zhang, Liu, and Wang]{Zhang2026sensors}
H.~Zhang, J.~Liu, and Z.~Wang.
\newblock {Edge--Point Cloud Fusion for Geometric Fitting of Cylinder
  Parameters Using Single-View {RGB-D} Data}.
\newblock \emph{Sensors}, 26\penalty0 (5):\penalty0 1687, 2026.
\newblock \doi{10.3390/s26051687}.
\newblock URL \url{https://doi.org/10.3390/s26051687}.

\bibitem[Zhang et~al.(2025)Zhang, Tian, Ma, and Wang]{Zhang2025tim}
H.~Zhang, Y.~Tian, S.~Ma, and Z.~Wang.
\newblock {Cylinder Fitting Using Orthonormal Representation in Noisy Point
  Clouds}.
\newblock \emph{IEEE Transactions on Instrumentation and Measurement},
  74:\penalty0 5049711, 2025.
\newblock \doi{10.1109/TIM.2025.3636641}.
\newblock URL \url{https://doi.org/10.1109/TIM.2025.3636641}.

\bibitem[Kettner and Welzl(1997)]{Kettner1997}
Lutz Kettner and Emo Welzl.
\newblock {Contour Edge Analysis for Polyhedron Projections}.
\newblock In \emph{Geometric Modeling: Theory and Practice}, pages 379--394.
  1997.
\newblock \doi{10.1007/978-3-642-60607-6_25}.
\newblock URL \url{https://doi.org/10.3929/ethz-a-006651848}.

\bibitem[Biedl et~al.(2011)Biedl, Hasan, and L{\'{o}}pez-Ortiz]{Biedl2011}
Therese~C. Biedl, Masud Hasan, and Alejandro L{\'{o}}pez-Ortiz.
\newblock {Efficient view point selection for silhouettes of convex polyhedra}.
\newblock \emph{Computational Geometry: Theory and Applications}, 44\penalty0
  (8):\penalty0 399--408, 2011.
\newblock ISSN 09257721.
\newblock \doi{10.1016/j.comgeo.2011.04.001}.

\bibitem[Glisse and Lazard(2003)]{glisse2003theoretical}
Marc Glisse and Sylvain Lazard.
\newblock On the theoretical complexity of the silhouette of a polyhedron.
\newblock Master's thesis, INRIA Lorraine, Nancy, 2003.

\end{thebibliography}

\end{document}